\documentclass{article}
\usepackage[T1]{fontenc}
\usepackage{graphicx,booktabs,amsmath,amssymb}
\usepackage[normalem]{ulem}
\usepackage{xcolor}
\usepackage{hyperref}
\usepackage[preprint]{icml2027}
\usepackage{subcaption}
\AtBeginDocument{\DeclareFontShape{T1}{ptm}{m}{scit}{<-> ec-qtmri-sc}{}}
\newtheorem{proposition}{Proposition}
\newcommand{\one}{\mathbf{1}}
\newcommand{\E}{\mathbb{E}}

\icmltitlerunning{\textsc{SCALE}: Size-Conditioned Approximation of Data Shapley}
\begin{document}
\twocolumn[
\icmltitle{SCALE: Size-Conditioned Approximation of Data Shapley \mbox{via Local Expansions}}
\begin{icmlauthorlist}
\icmlauthor{Xiaokai Mao}{zju}
\icmlauthor{Jinfei Liu}{zju}
\end{icmlauthorlist}
\icmlaffiliation{zju}{Zhejiang University}
\icmlcorrespondingauthor{Jinfei Liu}{jinfeiliu@zju.edu.cn}
\icmlkeywords{data valuation, Shapley value, implicit differentiation}
\vskip 0.3in
]
\printAffiliationsAndNotice{}

\begin{abstract}
Data Shapley offers a principled framework for data valuation, but direct computation is prohibitive because it requires retraining models on an exponential number of subsets. Existing methods based on coalition sampling or influence approximations often remain computationally expensive or yield inaccurate estimates. In this paper, we propose \textsc{SCALE} (\textbf{S}ize-\textbf{C}onditioned \textbf{A}pproximation of Data Shapley via \textbf{L}ocal \textbf{E}xpansions), which constructs shared reference models at different coalition sizes in a continuous training-weight space and applies first- and second-order local expansions to approximate coalition utilities or marginal contributions. By exploiting the polynomial structure of these approximations and known within-size inclusion probabilities, \textsc{SCALE} obtains analytical Data Shapley estimates without coalition sampling or per-coalition retraining. Across seven classification benchmarks, \textsc{SCALE} reduces RMSE by $2.3\times$--$323\times$ over influence baselines, reaches the reported accuracy targets in less time than the matched sampling baselines, and outperforms both families in label detection and data removal on a noisy CIFAR-10 MLP.
\end{abstract}

\section{Introduction}
Training data plays a fundamental role in machine learning~\citep{sun2017data,muennighoff2023scaling}, yet individual data points contribute differently to model performance~\citep{feldman2020memorize,paul2021diet}. Data valuation aims to quantify these contributions and supports various applications, including data selection~\citep{lin2025selection}, data cleaning~\citep{wang2023banzhaf}, and data acquisition~\citep{ghorbani2022active}. Among existing data valuation methods, Data Shapley has emerged as a principled approach that measures the value of each training data point by averaging its marginal contributions over all possible training subsets~\citep{ds}. Grounded in cooperative game theory~\citep{shapley1953}, Data Shapley satisfies several desirable axioms, including efficiency, symmetry, additivity, and the null-player property~\citep{beta}, providing a theoretical foundation for allocating model utility among training data points.

Despite these desirable theoretical properties, exact Shapley value computation is $\#P$-hard in general~\citep{deng1994complexity}. This computational burden is particularly severe in machine learning, where each data point acts as a player. For a training dataset of $n$ points, direct computation requires evaluating the utility $v(S)$ on all $2^n$ subsets $S$, and each evaluation is itself expensive because it involves retraining a model on $S$ and measuring its validation performance~\citep{inrun}. Together, these two bottlenecks make exact Data Shapley impractical even for moderately sized datasets~\citep{localized2025}.

Existing methods address these two bottlenecks separately. Sampling-based estimators reduce the number of utility evaluations through permutation~\citep{ds} and stratified sampling~\citep{castro2017,wu2023}, while more recent methods improve sample efficiency by reusing coalition utilities across points, including Complementary Contribution~\citep{cc}, Stratified SVARM~\citep{svarm}, One Sample Fits All~\citep{ofa}, and differential matrix estimation~\citep{diffmatrix}. However, these methods may still require numerous evaluations to achieve accurate estimates, each involving model retraining.
In parallel, influence-based methods lower utility evaluation cost by using local derivatives to approximate marginal contributions~\citep{jia}. Yet these local approximations may introduce substantial errors, limiting the accuracy of the resulting estimates.
Other methods, such as In-Run Data Shapley, avoid repeated retraining by valuing data along a single training trajectory~\citep{inrun}, which targets a different valuation objective from retraining-based Data Shapley. Despite these advances, obtaining accurate estimates of retraining-based Data Shapley at low computational cost remains challenging. This raises a natural question: \textit{Can we accurately estimate  Data Shapley without coalition sampling or per-coalition retraining?}

In this paper, we propose \textsc{SCALE} (\textbf{S}ize-\textbf{C}onditioned \textbf{A}pproximation of Data Shapley via \textbf{L}ocal \textbf{E}xpansions), a framework for estimating Data Shapley without per-coalition retraining or coalition sampling. To avoid retraining for each subset, we relax discrete subset membership to continuous training weights and differentiate the utility with respect to these weights~\citep{koh2017influence}, using local expansions to approximate $v(S)$. Rather than extrapolating from a single full-data fit or fitting separate models on sampled coalitions, \textsc{SCALE} anchors these expansions at a shared reference model for each coalition size using uniform weights equal to the mean coalition membership (e.g., $\frac{k}{n}$ for size $k$). Around these reference models, we develop two estimation strategies: \textsc{SCALE-U} approximates coalition utilities at each size, whereas \textsc{SCALE-M} directly approximates marginal contributions. Applying first- and second-order local expansions under each strategy yields four estimators: \textsc{SCALE-U1}, \textsc{SCALE-U2}, \textsc{SCALE-M1}, and \textsc{SCALE-M2}.

Even when local approximations avoid per-coalition retraining, directly computing Shapley values still requires summing over $2^n$ coalitions. Our key observation is that because all coalitions of a given size share the same reference model, these local expansions are low-degree polynomials in the binary coalition membership indicators. At any fixed coalition size, the probabilities of including individual data points and pairs of data points admit exact closed-form expressions, allowing us to evaluate the expected linear and quadratic terms analytically. Aggregating these expectations across coalition sizes yields deterministic Data Shapley estimates without coalition sampling.

Our main contributions are summarized as follows:
\begin{itemize}
    \item We propose \textsc{SCALE}, a framework that combines size-conditioned local expansions with analytical aggregation to estimate Data Shapley without coalition sampling or per-coalition retraining. We develop four estimators based on utility and marginal contribution approximations.

    \item We theoretically characterize how local approximation errors affect Shapley estimation accuracy and establish a connection between \textsc{SCALE-M1} and continuous path integration, allowing the number of reference models to be chosen independently of the dataset size.

    \item Extensive experiments demonstrate that \textsc{SCALE-M1} achieves $2.3\times$--$323\times$ lower RMSE than influence-based baselines and lower single-core runtimes than the accuracy-matched sampling baselines, while delivering strong downstream performance under limited computational budgets.
\end{itemize}

\subsection{Related Work}
Beyond the sampling-, influence-, and kernel- or trajectory-based Data Shapley approximations discussed above, exact computation is tractable for specialized models such as nearest-neighbor classifiers \citep{knnshapley}, while Beta Shapley alters the valuation target by assigning non-uniform weights to coalition sizes \citep{beta}; in contrast, \textsc{SCALE} targets standard retraining-based Data Shapley for smooth regularized learning objectives. Methodologically, our local expansions build on the infinitesimal jackknife and its higher-order extensions \citep{ij,hoij}, which characterize how fitted parameters vary with training weights; \textsc{SCALE} uses these derivatives to construct size-conditioned approximations and evaluates their expectations analytically. Finally, \textsc{SCALE-M1} relates to integrated gradients applied to training weights \citep{ig}, differing from Owen's multilinear extension \citep{owen1972} by evaluating fractional-weight models rather than averaging discrete coalitions, as analyzed in Section~\ref{sec:marginal} (see Appendix~\ref{app:related} for extended discussion).

\section{Problem Formulation}\label{sec:setup}
In this section, we formulate retraining-based Data Shapley and introduce the continuous relaxation and utility derivatives underlying \textsc{SCALE}.
\subsection{Data Shapley}
Let $N=\{1,\ldots,n\}$ denote the index set of training data points and $\boldsymbol{\theta}\in\mathbb{R}^d$ the model parameters. Common validation utilities include accuracy~\citep{wang2023tknn} and negative loss~\citep{beta}. Following the latter, we set $U(\boldsymbol{\theta})=L_{\mathrm{val}}(\mathbf{0})-L_{\mathrm{val}}(\boldsymbol{\theta})$, where $L_{\mathrm{val}}(\boldsymbol{\theta})$ is the mean cross-entropy loss on a fixed validation set.

For any training coalition $S\subseteq N$, the model parameters are given by $\boldsymbol{\theta}_S=\arg\min_{\boldsymbol{\theta}}(\sum_{i\in S}\ell_i(\boldsymbol{\theta})+\frac{\lambda}{2}\|\boldsymbol{\theta}\|^2)$, where $\ell_i(\boldsymbol{\theta})$ is the convex training loss of data point $i$ and $\lambda>0$ is a fixed regularization parameter. This objective follows the sum-loss formulation of LIBLINEAR for logistic regression~\citep{fan08a,lin08b} and admits a Bayesian MAP interpretation with a fixed Gaussian prior for negative log-likelihood losses~\citep{deheide2020}. The coalition utility is defined as $v(S)=U(\boldsymbol{\theta}_S)$, with $\boldsymbol{\theta}_{\varnothing}=\mathbf{0}$ and $v(\varnothing)=0$ for the empty coalition.

The marginal contribution of data point $i$ to a coalition $S\subseteq N\setminus\{i\}$ is $\Delta_i v(S)=v(S\cup\{i\})-v(S)$. Let $S_k^{-i}$ be a uniformly random $k$-subset of $N\setminus\{i\}$. The Shapley value of data point $i$ can be written as
\begin{equation}
\phi_i(v)=\frac{1}{n}\sum_{k=0}^{n-1}
\underbrace{\E[\Delta_i v(S_k^{-i})]}_{\mu_{i,k}},
\label{eq:sv}
\end{equation}
which allows us to estimate Data Shapley separately at each coalition size.

\subsection{Continuous Relaxation and Utility Derivatives}
\label{sec:continuous_utility}

Inspired by influence functions~\citep{koh2017influence}, we approximate coalition utilities via local derivatives by relaxing the binary coalition indicator $\mathbf{1}_S\in\{0,1\}^n$ to a continuous training-weight vector $\mathbf{s}=(s_1,\ldots,s_n)^\top\in[0,1]^n$. We define the weighted training objective
\[
L(\boldsymbol{\theta},\mathbf{s})=\sum_{i=1}^n s_i\ell_i(\boldsymbol{\theta})+\frac{\lambda}{2}\|\boldsymbol{\theta}\|^2,
\]
with minimizer $\boldsymbol{\theta}(\mathbf{s})=\arg\min_{\boldsymbol{\theta}\in\mathbb{R}^d}L(\boldsymbol{\theta},\mathbf{s})$ and continuous utility $F(\mathbf{s})=U(\boldsymbol{\theta}(\mathbf{s}))$, recovering $\boldsymbol{\theta}(\mathbf{1}_S)=\boldsymbol{\theta}_S$ and $F(\mathbf{1}_S)=v(S)$ at binary weights.

Assume that each $\ell_i$ is twice continuously differentiable and $U$ is continuously differentiable. Since $\lambda>0$, $L(\boldsymbol{\theta},\mathbf{s})$ is strongly convex in $\boldsymbol{\theta}$ with a unique minimizer and a positive definite Hessian $H(\mathbf{s})=\nabla_{\boldsymbol{\theta}}^2 L(\boldsymbol{\theta}(\mathbf{s}),\mathbf{s})$. Differentiating the first-order optimality condition $\nabla_{\boldsymbol{\theta}} L(\boldsymbol{\theta}(\mathbf{s}),\mathbf{s})=\mathbf{0}$ with respect to $s_i$ yields $\frac{\partial\boldsymbol{\theta}(\mathbf{s})}{\partial s_i}=-H(\mathbf{s})^{-1}\mathbf{g}_i(\boldsymbol{\theta}(\mathbf{s}))$, where $\mathbf{g}_i(\boldsymbol{\theta})=\nabla_{\boldsymbol{\theta}}\ell_i(\boldsymbol{\theta})$. By the chain rule and the symmetry of $H(\mathbf{s})$,
\[
\frac{\partial F(\mathbf{s})}{\partial s_i} = -\mathbf{g}_i(\boldsymbol{\theta}(\mathbf{s}))^\top \mathbf{h}(\mathbf{s}),
\]
where $\mathbf{h}(\mathbf{s})$ solves $H(\mathbf{s})\mathbf{h}(\mathbf{s})=\nabla_{\boldsymbol{\theta}} U(\boldsymbol{\theta}(\mathbf{s}))$. Thus, at any weight vector $\mathbf{s}$, all $n$ first-order derivatives can be computed using a single linear solve and $n$ inner products.

For second-order local approximations, we further assume that each $\ell_i$ is three times continuously differentiable and $U$ is twice continuously differentiable, and define the weight Hessian $B(\mathbf{s})=\nabla_{\mathbf{s}}^2 F(\mathbf{s})$ with entries $B_{ij}(\mathbf{s})=\frac{\partial^2 F(\mathbf{s})}{\partial s_i\partial s_j}$.

\section{Approximation of Coalition Utilities}
\label{sec:utility}
Building on the size-wise decomposition~\eqref{eq:sv} and the continuous utility $F(\mathbf{s})$ from Section~\ref{sec:setup}, we now approximate coalition utilities directly at each coalition size. 

\subsection{Size-Conditioned Local Expansions}
Using the derivatives of $F(\mathbf{s})$ at a reference weight vector, we can approximate $v(S)=F(\mathbf{1}_S)$ via local expansions as the coalition $S$ varies, without per-coalition retraining. However, using a single full-data model as the reference requires large weight perturbations for small coalitions, which can degrade local accuracy~\citep{koh2019accuracy,basu2020second}. Conversely, fitting a separate model for each coalition is computationally prohibitive. We therefore construct a shared reference model for each coalition size.

For coalitions of size $k$, we seek a reference weight vector $\bar{\mathbf{s}}_k^{\mathrm{U}}$ that minimizes the expected squared Euclidean distance to their membership vectors, i.e., $\bar{\mathbf{s}}_k^{\mathrm{U}}=\arg\min_{\mathbf{c}\in[0,1]^n}\E[\|\mathbf{1}_S-\mathbf{c}\|^2\mid |S|=k]$, where $S$ is drawn uniformly from all coalitions of size $k$. Since each data point is included with probability $\frac{k}{n}$, the minimizer is the expected membership vector $\bar{\mathbf{s}}_k^{\mathrm{U}}=\E[\mathbf{1}_S\mid |S|=k]=\frac{k}{n}\mathbf{1}$, where $\mathbf{1}$ denotes the all-ones vector. The corresponding reference model is obtained by training on the full dataset with uniform weights $\frac{k}{n}$,
\[
\boldsymbol{\theta}_k=\boldsymbol{\theta}(\bar{\mathbf{s}}_k^{\mathrm{U}})
=\arg\min_{\boldsymbol{\theta}}\left[
\frac{k}{n}\sum_{i=1}^n\ell_i(\boldsymbol{\theta})
+\frac{\lambda}{2}\|\boldsymbol{\theta}\|^2
\right].
\]

At each reference point $\bar{\mathbf{s}}_k^{\mathrm{U}}$, let $\mathbf{a}_k^{\mathrm{U}}=\nabla_{\mathbf{s}} F(\bar{\mathbf{s}}_k^{\mathrm{U}})$ and $B_k^{\mathrm{U}}=\nabla_{\mathbf{s}}^2 F(\bar{\mathbf{s}}_k^{\mathrm{U}})$ denote the gradient and Hessian of $F$, respectively. We construct first- and second-order Taylor approximations of $F(\mathbf{s})$ around $\bar{\mathbf{s}}_k^{\mathrm{U}}$ as
\begin{align*}
q_k^{(1)}(\mathbf{s})
&=F(\bar{\mathbf{s}}_k^{\mathrm{U}})+(\mathbf{a}_k^{\mathrm{U}})^\top(\mathbf{s}-\bar{\mathbf{s}}_k^{\mathrm{U}}),\\
q_k^{(2)}(\mathbf{s})
&=q_k^{(1)}(\mathbf{s})+\frac{1}{2}(\mathbf{s}-\bar{\mathbf{s}}_k^{\mathrm{U}})^\top B_k^{\mathrm{U}}(\mathbf{s}-\bar{\mathbf{s}}_k^{\mathrm{U}}),
\end{align*}
where the first-order expansion captures the linear effects of weight changes and the second-order expansion further accounts for local curvature.

For any coalition $S$ of size $k$, we approximate its utility $v(S)=F(\mathbf{1}_S)$ by evaluating $q_k^{(r)}$ at $\mathbf{1}_S$. Because all coalitions of size $k$ share a common expansion, this avoids additional model training. We thus define the utility-based approximate games $\tilde{v}^{\mathrm{U}r}(S)=q_{|S|}^{(r)}(\mathbf{1}_S)$ ($r\in\{1,2\}$) and obtain the Shapley estimates $\hat{\phi}_i^{\mathrm{U}r}=\phi_i(\tilde{v}^{\mathrm{U}r})$.

\subsection{Analytical Shapley Computation}
Although the approximate games avoid retraining on individual coalitions, direct Shapley computation still requires summing over all $2^n$ coalitions. By exploiting the polynomial structure of these approximations, we can compute the Shapley values of the approximate games analytically without coalition sampling.

To do so, we first align the Shapley sum with our size-conditioned expansions. In Equation~\eqref{eq:sv}, each marginal contribution compares two coalitions of sizes $k+1$ and $k$, which are approximated using different reference models. Inspired by the decomposition in Stratified SVARM~\citep{svarm}, we regroup utility terms by coalition size so that coalitions including and excluding data point $i$ are compared at each intermediate size under a shared Taylor expansion.

\begin{proposition}[Allocation by coalition size]
\label{prop:size_allocation}
For any utility function $v:2^N\to\mathbb{R}$ and $k\in\{1,\ldots,n-1\}$, let
\(
C_{i,k}(v)=
\E[v(S)\mid |S|=k,i\in S]
-\E[v(S)\mid |S|=k,i\notin S]
\)
denote the inclusion contrast at coalition size $k$, where $S$ is drawn uniformly from all coalitions of size $k$. Then the Shapley value of data point $i$ can be expressed as
\begin{equation}
\phi_i(v)=
\frac{v(N)-v(\varnothing)}{n}
+\frac{1}{n}\sum_{k=1}^{n-1}C_{i,k}(v).
\label{eq:size_contrast}
\end{equation}
\end{proposition}

All omitted proofs are deferred to Appendix~\ref{app:proofs}. Applying Proposition~\ref{prop:size_allocation} to $\tilde{v}^{\mathrm{U}r}$, we need to compute the inclusion contrast
\begin{align*}
C_{i,k}(\tilde{v}^{\mathrm{U}r})
={}&\E[q_k^{(r)}(\mathbf{z})\mid |S|=k,z_i=1]\\
&-\E[q_k^{(r)}(\mathbf{z})\mid |S|=k,z_i=0],
\end{align*}
where $\mathbf{z}=\mathbf{1}_S$. Since the Taylor coefficients are fixed at each coalition size, computing the conditional expectations of $q_k^{(r)}(\mathbf{z})$ ($r\in\{1,2\}$) reduces, by linearity of expectation, to computing the first- and second-order conditional moments of $\mathbf{z}$.

Specifically, let $b=z_i\in\{0,1\}$ indicate whether data point $i$ is included in $S$. Given $|S|=k$ and $z_i=b$, the remaining $k-b$ data points are drawn uniformly from $N\setminus\{i\}$. For any $j\neq i$ with $n>1$, we have
\begin{equation}
\E[z_j\mid |S|=k,z_i=b]
=\frac{k-b}{n-1},
\label{eq:first_moment}
\end{equation}
and for any distinct $j,l\neq i$ with $n>2$,
\begin{equation}
\E[z_jz_l\mid |S|=k,z_i=b]
=\frac{(k-b)(k-b-1)}{(n-1)(n-2)}.
\label{eq:second_moment}
\end{equation}

Substituting these conditional moments, together with $z_i=b$ and $z_j^2=z_j$, into the above expectations gives closed-form inclusion contrasts. Since $\bar{\mathbf{s}}_0^{\mathrm{U}}=\mathbf{1}_\varnothing$ and $\bar{\mathbf{s}}_n^{\mathrm{U}}=\mathbf{1}_N$, both approximate games recover the exact endpoint utilities. Combining these results with Equation~\eqref{eq:size_contrast} yields the following first- and second-order estimators, which we refer to as \textsc{SCALE-U1} and \textsc{SCALE-U2}, respectively.

\begin{proposition}[Analytical utility-based estimators]
\label{prop:analytical_utility}
Let $\Delta v=v(N)-v(\varnothing)$, $a_{i,k}^{\mathrm{U}}=(\mathbf{a}_k^{\mathrm{U}})_i$, and $\bar{a}_k^{\mathrm{U}}=\frac{1}{n}\sum_{j=1}^n a_{j,k}^{\mathrm{U}}$. For $n>1$, \textsc{SCALE-U1} estimates the Shapley value as
\begin{equation}
\hat{\phi}_i^{\mathrm{U1}}
=\frac{\Delta v}{n}
+\frac{1}{n-1}\sum_{k=1}^{n-1}
(a_{i,k}^{\mathrm{U}}-\bar{a}_k^{\mathrm{U}}).
\label{eq:scale_u1}
\end{equation}
Let $P=I-\frac{1}{n}\mathbf{1}\mathbf{1}^\top$ be the projection matrix onto the zero-sum subspace, $d_{i,k}=(PB_k^{\mathrm{U}}P)_{ii}$, and $\bar{d}_k=\frac{1}{n}\sum_{j=1}^n d_{j,k}$. For $n>2$, \textsc{SCALE-U2} estimates the Shapley value as
\begin{equation}
\hat{\phi}_i^{\mathrm{U2}}
=\hat{\phi}_i^{\mathrm{U1}}
+\frac{1}{2(n-1)(n-2)}
\sum_{k=1}^{n-1}(n-2k)(d_{i,k}-\bar{d}_k).
\label{eq:scale_u2}
\end{equation}
\end{proposition}

Equation~\eqref{eq:scale_u1} starts from an equal share of the total utility gain and adjusts it using centered first-order derivatives across coalition sizes, while Equation~\eqref{eq:scale_u2} further incorporates a size-dependent curvature correction.

\subsection{Theoretical Analysis}
\label{sec:utility_theory}

While \textsc{SCALE-U1} and \textsc{SCALE-U2} compute the exact Shapley values of the approximate games, their estimates may differ from those of the original game. Let $e^{\mathrm{U}r}(S)=\tilde{v}^{\mathrm{U}r}(S)-v(S)$ denote the utility approximation error for $r\in\{1,2\}$. The following proposition characterizes how utility approximation errors translate into Shapley estimation errors.

\begin{proposition}[Shapley error decomposition]
\label{prop:shapley_error}
For $r\in\{1,2\}$, the Shapley estimation error of data point $i$ is given by
\begin{equation}
\hat{\phi}_i^{\mathrm{U}r}-\phi_i(v)
=\frac{1}{n}\sum_{k=1}^{n-1}C_{i,k}(e^{\mathrm{U}r}),
\label{eq:shapley_error}
\end{equation}
where $C_{i,k}(e^{\mathrm{U}r})=\frac{\operatorname{Cov}(e^{\mathrm{U}r}(S),z_i\mid |S|=k)}{p_k(1-p_k)}$, $S$ is drawn uniformly from all coalitions of size $k$, $z_i=(\mathbf{1}_S)_i$, and $p_k=\frac{k}{n}$.
\end{proposition}

Proposition~\ref{prop:shapley_error} highlights two properties of Shapley estimation errors. First, at each intermediate size $k$, the inclusion contrast depends on the covariance between utility approximation errors and coalition membership. In particular, utility errors that are constant across coalitions of the same size cancel completely. Second, the signed inclusion contrasts of utility errors may cancel across coalition sizes.

\paragraph{Error bounds.}
Let $\epsilon_k^{\mathrm{U}r}=\max_{|S|=k}|e^{\mathrm{U}r}(S)|$ denote the worst-case utility approximation error at coalition size $k$. For any coalition $S$ of size $k$, let $\rho_k=\|\mathbf{1}_S-\bar{\mathbf{s}}_k^{\mathrm{U}}\|=\sqrt{\frac{k(n-k)}{n}}$ denote the Euclidean distance between its membership vector and the reference point. Note that $\rho_k$ depends only on the coalition size $k$. Let $M_{j,k}$ be an upper bound on the operator norm of the $j$th derivative of $F$ along all line segments connecting $\bar{\mathbf{s}}_k^{\mathrm{U}}$ to the membership vectors of size-$k$ coalitions. Assuming $F$ is $(r+1)$-times continuously differentiable for $r\in\{1,2\}$, Taylor's theorem gives $\epsilon_k^{\mathrm{U}r}\leq\frac{M_{r+1,k}}{(r+1)!}\rho_k^{r+1}$. 
Combining this Taylor remainder bound with Equation~\eqref{eq:shapley_error} and applying the triangle inequality, we obtain
\begin{equation}
\left|\hat{\phi}_i^{\mathrm{U}r}-\phi_i(v)\right|
\leq\frac{2}{n(r+1)!}
\sum_{k=1}^{n-1}M_{r+1,k}\rho_k^{r+1}.
\label{eq:shapley_error_bound}
\end{equation}

\paragraph{Utility accuracy versus Shapley accuracy.}
Proposition~\ref{prop:shapley_error} implies that reducing utility approximation errors does not necessarily improve Shapley estimation accuracy. A clear example arises when $n>2$ is even and $k=\frac{n}{2}$. Due to the factor $n-2k$ in Equation~\eqref{eq:scale_u2}, the quadratic correction to the Shapley estimate at this size vanishes, giving
\[
C_{i,k}(\tilde{v}^{\mathrm{U2}})
=C_{i,k}(\tilde{v}^{\mathrm{U1}}),
\qquad k=\frac{n}{2}.
\]
Thus, even if the second-order expansion improves utility approximation at this size, the corresponding contribution to the Shapley estimate remains unchanged. Improving utility approximations alone may therefore be insufficient for accurate Data Shapley estimation. In the next section, we explore an alternative strategy that directly approximates marginal contributions.

\section{Approximation of Marginal Contributions}
\label{sec:marginal}

In Section~\ref{sec:utility}, \textsc{SCALE-U} estimates Data Shapley by approximating coalition utilities and computing the exact Shapley values of the resulting games. As shown in Section~\ref{sec:utility_theory}, however, smaller utility errors do not necessarily yield higher Shapley accuracy. This motivates an alternative strategy, \textsc{SCALE-M}, which targets expected marginal contributions directly.

Let $\mathbf{e}_i\in\mathbb{R}^n$ denote the $i$th standard basis vector. In the continuous training-weight space, adding data point $i$ to a coalition $S\subseteq N\setminus\{i\}$ increases its weight from $0$ to $1$ while keeping all other weights fixed. By the fundamental theorem of calculus,
\begin{equation}
\Delta_i v(S)
=F(\mathbf{1}_S+\mathbf{e}_i)-F(\mathbf{1}_S)
=\int_0^1\partial_i F(\mathbf{1}_S+\tau\mathbf{e}_i)\,d\tau,
\label{eq:marginal_integral}
\end{equation}
where $\partial_i F(\mathbf{s})=\frac{\partial F(\mathbf{s})}{\partial s_i}$.

For any $k\in\{0,\ldots,n-1\}$, let $\tau\sim\mathrm{Uniform}[0,1]$ be independent of $S_k^{-i}$ and define the random weight vector $\mathbf{X}_{i,k}=\mathbf{1}_{S_k^{-i}}+\tau\mathbf{e}_i$. The expected marginal contribution in Equation~\eqref{eq:sv} can then be expressed as
\begin{equation}
\mu_{i,k}
=\E_{S_k^{-i},\tau}[\partial_i F(\mathbf{X}_{i,k})].
\label{eq:expected_marginal}
\end{equation}
This representation allows \textsc{SCALE-M} to estimate expected marginal contributions by locally approximating the partial derivatives of $F$ rather than $F$ itself.

\subsection{Size-Conditioned Marginal Approximation}
\label{sec:marginal_approx}

To approximate the expectation in Equation~\eqref{eq:expected_marginal}, we first select a reference point for the local expansion of $\partial_i F$. As in Section~\ref{sec:utility}, a natural choice is the mean of the random weight vector. For each predecessor size $k\in\{0,\ldots,n-1\}$, the coordinates of $\E[\mathbf{X}_{i,k}]$ are given by
\[
\E[(\mathbf{X}_{i,k})_j]=
\begin{cases}
\frac{1}{2}, & j=i,\\
\frac{k}{n-1}, & j\neq i\quad(n>1).
\end{cases}
\]
Since $\E[\mathbf{X}_{i,k}]$ generally depends on the target data point $i$, expanding around this mean would require separate reference models for different data points. To construct a shared reference model at each predecessor size $k$, we minimize the average expected squared Euclidean distance over all data points by setting
\[
\bar{\mathbf{s}}_k^{\mathrm{M}}
=\arg\min_{\mathbf{c}\in[0,1]^n}
\frac{1}{n}\sum_{i=1}^n
\E\left[\|\mathbf{X}_{i,k}-\mathbf{c}\|^2\right].
\]
 The minimizer is $\bar{\mathbf{s}}_k^{\mathrm{M}}=\frac{1}{n}\sum_{i=1}^n\E[\mathbf{X}_{i,k}]$. Averaging the coordinate expectations above over $i\in N$ directly yields $\bar{\mathbf{s}}_k^{\mathrm{M}}=\frac{2k+1}{2n}\mathbf{1}$, which is the midpoint between $\bar{\mathbf{s}}_k^{\mathrm{U}}$ and $\bar{\mathbf{s}}_{k+1}^{\mathrm{U}}$. The corresponding reference model is trained on the full dataset with uniform weights $\frac{2k+1}{2n}$.

At each reference point $\bar{\mathbf{s}}_k^{\mathrm{M}}$, let $\mathbf{a}_k^{\mathrm{M}}=\nabla_{\mathbf{s}}F(\bar{\mathbf{s}}_k^{\mathrm{M}})$ and $B_k^{\mathrm{M}}=\nabla_{\mathbf{s}}^2F(\bar{\mathbf{s}}_k^{\mathrm{M}})$ denote the gradient and Hessian of $F$, with $a_{i,k}^{\mathrm{M}}=(\mathbf{a}_k^{\mathrm{M}})_i$. Substituting the constant and linear Taylor approximations of $\partial_i F(\mathbf{X}_{i,k})$ around $\bar{\mathbf{s}}_k^{\mathrm{M}}$ into Equation~\eqref{eq:expected_marginal} gives
\begin{align*}
\hat{\mu}_{i,k}^{\mathrm{M1}}
&=a_{i,k}^{\mathrm{M}},\\
\hat{\mu}_{i,k}^{\mathrm{M2}}
&=a_{i,k}^{\mathrm{M}}+\mathbf{e}_i^\top B_k^{\mathrm{M}}
(\E[\mathbf{X}_{i,k}]-\bar{\mathbf{s}}_k^{\mathrm{M}}).
\end{align*}
Using the coordinate expectations above and aggregating the estimated marginal contributions via Equation~\eqref{eq:sv}, we obtain the following closed-form estimators, referred to as \textsc{SCALE-M1} and \textsc{SCALE-M2}, respectively.

\begin{proposition}[Analytical marginal-based estimators]
\label{prop:analytical_marginal}
\textsc{SCALE-M1} estimates the Shapley value as
\begin{equation}
\hat{\phi}_i^{\mathrm{M1}}
=\frac{1}{n}\sum_{k=0}^{n-1}a_{i,k}^{\mathrm{M}}
=\frac{1}{n}\sum_{k=0}^{n-1}
\partial_i F\left(\frac{2k+1}{2n}\mathbf{1}\right).
\label{eq:scale_m1}
\end{equation}
For $n>1$, let $\delta_{i,k}=\frac{n-2k-1}{2n}\bigl((B_k^{\mathrm{M}})_{ii}-\frac{1}{n-1}\sum_{j\neq i}(B_k^{\mathrm{M}})_{ij}\bigr)$. Then \textsc{SCALE-M2} estimates the Shapley value as
\begin{equation}
\hat{\phi}_i^{\mathrm{M2}}
=\hat{\phi}_i^{\mathrm{M1}}
+\frac{1}{n}\sum_{k=0}^{n-1}\delta_{i,k}.
\label{eq:scale_m2}
\end{equation}
\end{proposition}

While \textsc{SCALE-M1} evaluates $\partial_i F$ directly at the shared reference point $\bar{\mathbf{s}}_k^{\mathrm{M}}$, \textsc{SCALE-M2} uses second-order derivatives to account for the difference between $\E[\mathbf{X}_{i,k}]$ and $\bar{\mathbf{s}}_k^{\mathrm{M}}$. Both estimators reuse derivatives from a single reference model at each predecessor size to estimate marginal contributions for all data points without coalition sampling.

\paragraph{Continuous path interpretation.}
Let $a_i(t)=\partial_i F(t\mathbf{1})$ denote the weight derivative along the uniform-weight path for $t\in[0,1]$. Since $a_{i,k}^{\mathrm{M}}=a_i(\frac{2k+1}{2n})$, Equation~\eqref{eq:scale_m1} is precisely the composite midpoint approximation of the continuous path integral $\hat{\phi}_i^{\mathrm{M1},\infty}=\int_0^1 a_i(t)dt$, which corresponds to integrated gradients applied to the training weights~\citep{ig}. This interpretation allows the number of reference models to be chosen independently of the dataset size. More generally, using $m$ uniformly spaced midpoint nodes, we define
\begin{equation}
\hat{\phi}_i^{\mathrm{M1},m}
=\frac{1}{m}\sum_{j=0}^{m-1}
a_i\left(\frac{2j+1}{2m}\right).
\label{eq:midpoint_estimator}
\end{equation}
This estimator recovers \textsc{SCALE-M1} when $m=n$, while choosing $m<n$ further reduces the number of reference models. Section~\ref{sec:marginal_theory} analyzes the estimation error of $\hat{\phi}_i^{\mathrm{M1},m}$ and its dependence on $m$.

\subsection{Theoretical Analysis and Complexity}
\label{sec:marginal_theory}

Both \textsc{SCALE-M1} and \textsc{SCALE-M2} approximate marginal contributions using local derivatives at shared reference points. Their estimation errors can be characterized through the Taylor remainders at the two endpoints of each insertion path.

\begin{proposition}[Marginal error decomposition]
\label{prop:m2_error}
For $r\in\{1,2\}$ (with $n>1$ when $r=2$), let $R_k^{(r)}(\mathbf{x})$ denote the remainder of the $r$th-order Taylor expansion of $F(\mathbf{x})$ around $\bar{\mathbf{s}}_k^{\mathrm{M}}$, defined as $F(\mathbf{x})$ minus its $r$th-order Taylor polynomial. The Shapley estimation error of \textsc{SCALE-M}$r$ satisfies
\begin{equation}
\begin{aligned}
&\hat{\phi}_i^{\mathrm{M}r}-\phi_i(v)\\
&\quad=\frac{1}{n}\sum_{k=0}^{n-1}\E_{S_k^{-i}}\big[
R_k^{(r)}(\mathbf{1}_{S_k^{-i}})
-R_k^{(r)}(\mathbf{1}_{S_k^{-i}}+\mathbf{e}_i)
\big].
\end{aligned}
\label{eq:m2_error}
\end{equation}
\end{proposition}

Proposition~\ref{prop:m2_error} shows that the estimation error depends on the difference between the Taylor remainders rather than their individual magnitudes. Although \textsc{SCALE-M2} corrects the quadratic terms omitted by \textsc{SCALE-M1}, these terms may partially cancel with higher-order remainders, so incorporating second-order derivatives does not necessarily improve Shapley estimation accuracy. Notably, when $F$ is quadratic, both \textsc{SCALE-M2} and \textsc{SCALE-M1} recover the exact Shapley values, as $R_k^{(2)}$ vanishes and the quadratic corrections cancel across predecessor sizes ($\sum_{k=0}^{n-1}(n-2k-1)=0$).

\paragraph{Numerical integration and attribution errors.}
We further analyze the estimation error of \textsc{SCALE-M1} when using an arbitrary number $m$ of midpoint nodes. Although $\hat{\phi}_i^{\mathrm{M1},m}$ converges to the continuous path integral $\hat{\phi}_i^{\mathrm{M1},\infty}$ as $m$ increases, this integral does not necessarily coincide with the discrete Shapley value. To characterize their difference, we consider Owen's multilinear extension $M(\mathbf{s})=\E_{S\sim\mathbf{s}}[v(S)]$, where each data point $j$ is independently included in $S$ with probability $s_j$~\citep{owen1972}. The Shapley value admits the integral representation $\phi_i(v)=\int_0^1\partial_i M(t\mathbf{1})\,dt$, yielding the following error decomposition.

\begin{proposition}[Path error decomposition]
\label{prop:path_error}
For any positive integer $m$, the estimation error of $\hat{\phi}_i^{\mathrm{M1},m}$ satisfies
\begin{equation}
\begin{aligned}
\hat{\phi}_i^{\mathrm{M1},m}-\phi_i(v)
={}&\underbrace{
\hat{\phi}_i^{\mathrm{M1},m}
-\hat{\phi}_i^{\mathrm{M1},\infty}
}_{\text{Numerical integration error}}\\
&+\underbrace{
\int_0^1
\left[a_i(t)-\partial_i M(t\mathbf{1})\right]\,dt
}_{\text{Attribution error}}.
\end{aligned}
\label{eq:path_error}
\end{equation}
Furthermore, if $a_i(t)$ is twice continuously differentiable on $[0,1]$, then $\bigl|\hat{\phi}_i^{\mathrm{M1},m}-\hat{\phi}_i^{\mathrm{M1},\infty}\bigr|\leq\frac{1}{24m^2}\sup_{t\in[0,1]}|a_i''(t)|$.
\end{proposition}

Proposition~\ref{prop:path_error} shows that increasing $m$ reduces the upper bound on the numerical integration error at a rate of $O(m^{-2})$, but does not eliminate the attribution error. The latter arises because $F$ evaluates the utility of a model trained with continuous weights, whereas $M$ averages the utilities of models trained on discrete coalitions. Although the two functions agree at all binary vertices, their derivatives along the uniform-weight path may differ. For example, $F(\mathbf{s})=s_1^2s_2$ and $M(\mathbf{s})=s_1s_2$ agree on $\{0,1\}^2$ but yield different path allocations, $(\frac{2}{3},\frac{1}{3})$ and $(\frac{1}{2},\frac{1}{2})$. Thus, increasing the number of reference models alone does not guarantee exact Shapley recovery.

\paragraph{Computational complexity.}
\textsc{SCALE-U} uses $N_{\mathrm{ref}}=n-1$ reference models (plus one full-data fit if $v(N)$ is unavailable), whereas \textsc{SCALE-M} uses $N_{\mathrm{ref}}=n$, which reduces to $N_{\mathrm{ref}}=m$ for $\hat{\phi}_i^{\mathrm{M1},m}$. Let $T_{\mathrm{prep}}$ denote the per-reference cost of model fitting and assembling parameter gradients and the training Hessian, and $T_{\mathrm{curv}}$ the additional cost of curvature derivatives. For parameter dimension $d$, reusing one dense Hessian factorization per reference point, first-order estimators require one adjoint solve and $n$ inner products, costing $O(N_{\mathrm{ref}}(T_{\mathrm{prep}}+d^3+nd))$. Neither second-order estimator forms the full $n\times n$ weight Hessian: both $d_{i,k}$ and $\delta_{i,k}$ depend only on its diagonal and row sums (Appendix~\ref{app:moments}), requiring up to $n$ linear solves and curvature contractions for a total cost of $O(N_{\mathrm{ref}}(T_{\mathrm{prep}}+T_{\mathrm{curv}}+d^3+nd^2))$.

\begin{table*}[t]
\centering\footnotesize\setlength{\tabcolsep}{2.5pt}
\caption{RMSE ($\times10^4$) and Spearman $\rho$ against the Monte Carlo reference (best in bold), and single-core runtime. Largest-S uses one full-data fit; All-S reports ten-seed means at the original M1 timing budgets (Appendix~\ref{app:alls}, which also reports results at the runtimes below). Speedup divides the fastest standard baseline time to match \textsc{SCALE-M1}'s RMSE (underlined) by the \textsc{SCALE-M1} time. Sampler times are three-seed means.}
\label{tab:accuracy-time}
\newcommand{\highlightrow}{\noalign{\vbox to 0pt{\color[HTML]{F2F5FA}\hrule width \textwidth height \dimexpr\ht\strutbox+\dp\strutbox\relax\vss}}}
\newcommand{\datasetcell}[1]{\multicolumn{2}{c}{#1}}
\begin{tabular*}{\textwidth}{@{\extracolsep{\fill}}l*{7}{cc}@{}}
\toprule
Method & \datasetcell{Wine} & \datasetcell{Cancer} & \datasetcell{Diabetes} & \datasetcell{Wireless} & \datasetcell{Digits} & \datasetcell{CIFAR-10} & \datasetcell{Fashion-MNIST}\\
\cmidrule(lr){2-3}\cmidrule(lr){4-5}\cmidrule(lr){6-7}\cmidrule(lr){8-9}\cmidrule(lr){10-11}\cmidrule(lr){12-13}\cmidrule(lr){14-15}
\emph{Accuracy} & $\mathrm{RMSE}\,{\downarrow}$ & $\rho\,{\uparrow}$ & $\mathrm{RMSE}\,{\downarrow}$ & $\rho\,{\uparrow}$ & $\mathrm{RMSE}\,{\downarrow}$ & $\rho\,{\uparrow}$ & $\mathrm{RMSE}\,{\downarrow}$ & $\rho\,{\uparrow}$ & $\mathrm{RMSE}\,{\downarrow}$ & $\rho\,{\uparrow}$ & $\mathrm{RMSE}\,{\downarrow}$ & $\rho\,{\uparrow}$ & $\mathrm{RMSE}\,{\downarrow}$ & $\rho\,{\uparrow}$\\
Largest-S & 98.968 & .623 & 17.715 & .860 & 7.975 & .660 & 10.278 & .129 & 20.068 & .257 & 18.957 & .716 & 17.035 & .623\\
All-S & 240.178 & .779 & 15.169 & .819 & 11.046 & .826 & 11.238 & .209 & 821.627 & .562 & 2416.155 & .244 & 2153.365 & .258\\
\textsc{SCALE-U1} & 25.506 & .893 & 1.651 & .991 & 1.648 & .975 & 3.725 & .272 & 5.597 & .634 & 7.989 & .879 & 7.539 & .815\\
\textsc{SCALE-U2} & 24.543 & .901 & 1.561 & .992 & 1.567 & .978 & 3.701 & .274 & 5.367 & .668 & 7.108 & .894 & \textbf{6.833} & .829\\
\highlightrow
\textsc{SCALE-M1} & \textbf{23.606} & .933 & 1.130 & \textbf{.996} & 0.697 & \textbf{.996} & 2.765 & .539 & 4.642 & .771 & 7.488 & .913 & 7.408 & .852\\
\textsc{SCALE-M2} & 23.888 & \textbf{.939} & \textbf{1.105} & \textbf{.996} & \textbf{0.687} & \textbf{.996} & \textbf{2.751} & \textbf{.541} & \textbf{4.568} & \textbf{.797} & \textbf{6.865} & \textbf{.925} & 7.042 & \textbf{.863}\\
\midrule
\multicolumn{15}{l}{\emph{Single-core runtime (seconds $\downarrow$)}}\\
\textsc{SCALE-U1} & \datasetcell{0.1129} & \datasetcell{0.07186} & \datasetcell{0.1184} & \datasetcell{3.719} & \datasetcell{55.5} & \datasetcell{36.81} & \datasetcell{36.37}\\
\textsc{SCALE-U2} & \datasetcell{0.1602} & \datasetcell{0.1493} & \datasetcell{0.2479} & \datasetcell{6.884} & \datasetcell{157.6} & \datasetcell{145.5} & \datasetcell{144.4}\\
\highlightrow
\textbf{\textsc{SCALE-M1}} & \datasetcell{\textbf{0.1373}} & \datasetcell{\textbf{0.05933}} & \datasetcell{\textbf{0.1016}} & \datasetcell{\textbf{3.696}} & \datasetcell{\textbf{56.04}} & \datasetcell{\textbf{37.16}} & \datasetcell{\textbf{37.69}}\\
\textsc{SCALE-M2} & \datasetcell{0.15} & \datasetcell{0.124} & \datasetcell{0.2106} & \datasetcell{6.498} & \datasetcell{158.7} & \datasetcell{143.3} & \datasetcell{143.3}\\
\addlinespace[2pt]
MC & \datasetcell{13.53} & \datasetcell{623.6} & \datasetcell{cap} & \datasetcell{6,544} & \datasetcell{47,069} & \datasetcell{28,101} & \datasetcell{40,326}\\
TMC & \datasetcell{13.25} & \datasetcell{613.6} & \datasetcell{cap} & \datasetcell{5,911} & \datasetcell{38,576} & \datasetcell{27,041} & \datasetcell{38,492}\\
CC & \datasetcell{3.863} & \datasetcell{262.7} & \datasetcell{654.3} & \datasetcell{2,108} & \datasetcell{14,789} & \datasetcell{10,677} & \datasetcell{11,095}\\
CCN & \datasetcell{2.411} & \datasetcell{\uline{92.66}} & \datasetcell{\uline{136.7}} & \datasetcell{215.6} & \datasetcell{4,632} & \datasetcell{10,214} & \datasetcell{11,254}\\
OFA & \datasetcell{\uline{1.877}} & \datasetcell{102.1} & \datasetcell{240.3} & \datasetcell{445.9} & \datasetcell{6,569} & \datasetcell{7,449} & \datasetcell{\uline{7,513}}\\
S-Diff & \datasetcell{2.351} & \datasetcell{110.3} & \datasetcell{206.6} & \datasetcell{388.2} & \datasetcell{4,929} & \datasetcell{9,578} & \datasetcell{10,465}\\
Adalina & \datasetcell{2.318} & \datasetcell{125.8} & \datasetcell{306.9} & \datasetcell{419.2} & \datasetcell{5,710} & \datasetcell{\uline{6,819}} & \datasetcell{7,541}\\
Stratified SVARM & \datasetcell{2.347} & \datasetcell{96.81} & \datasetcell{166.9} & \datasetcell{\uline{175.3}} & \datasetcell{\uline{4,618}} & \datasetcell{11,440} & \datasetcell{10,449}\\
\midrule
\highlightrow
\textbf{Speedup ($\times$)} & \datasetcell{\textbf{13.7}} & \datasetcell{\textbf{1,561.7}} & \datasetcell{\textbf{1,345.7}} & \datasetcell{\textbf{47.4}} & \datasetcell{\textbf{82.4}} & \datasetcell{\textbf{183.5}} & \datasetcell{\textbf{199.3}}\\
\bottomrule
\end{tabular*}
\end{table*}

\section{Experiments}\label{sec:experiments}
We evaluate \textsc{SCALE} along three axes: valuation accuracy and runtime efficiency against sampling and influence baselines (Section~\ref{sec:exsetup}), quadrature convergence and rank preservation across midpoint node counts (Section~\ref{sec:node-scaling}), and rank-driven downstream utility under tight compute budgets (Section~\ref{sec:noisy-downstream}).

\paragraph{Datasets and models.}
We evaluate regularized logistic and softmax regression with fixed feature representations and a shared regularization parameter $\lambda$ on seven benchmarks: two binary tasks (Breast Cancer and OpenML Diabetes) and five multiclass tasks (Wine, Wireless, and Digits, as well as CIFAR-10 and Fashion-MNIST on frozen ResNet-18 features). Reference Data Shapley values are estimated via large-budget permutation Monte Carlo. For the noisy-label CIFAR-10 downstream task (Section~\ref{sec:noisy-downstream}), we additionally evaluate a regularized $\tanh$ MLP on frozen ResNet-18 features. Full dataset statistics, preprocessing, hyperparameters, and reference budgets (with standard errors) are deferred to Appendix~\ref{app:exp_details}.

\paragraph{Baselines.}
We compare \textsc{SCALE} against two families of retraining-based Data Shapley baselines: (i) \emph{sampling-based estimators}, including Permutation Monte Carlo (MC) and Truncated Monte Carlo (TMC) \citep{ds}, Complementary Contribution (CC) and its Neyman allocation variant (CCN) \citep{cc}, One Sample Fits All (OFA) \citep{ofa}, stratified differential matrix estimation (S-Diff) \citep{diffmatrix}, Adalina \citep{adalina}, and Stratified SVARM \citep{svarm}; and (ii) \emph{influence-based estimators} \citep{jia}, namely Largest-S Influence (deletion gains from one full-data fit) and All-S Influence (addition gains from sampled predecessor coalitions). All reported runtimes are single-core CPU times.

\subsection{Valuation Accuracy and Efficiency}\label{sec:exsetup}
We measure accuracy via RMSE and Spearman rank correlation ($\rho$) against the Monte Carlo reference. For sampling-based estimators, we report the single-core runtime needed to match \textsc{SCALE-M1}'s RMSE and the resulting speedup. Because influence baselines and \textsc{SCALE} both have nonzero approximation floors, we compare their accuracy directly using one full-data fit for Largest-S and the original per-task \textsc{SCALE-M1} timing budgets for All-S (Table~\ref{tab:allstime}(b)).

Across the seven benchmarks (Table~\ref{tab:accuracy-time}, top), marginal estimators consistently achieve higher $\rho$ than their utility counterparts and lower RMSE in every comparison except \textsc{SCALE-U2} versus \textsc{SCALE-M2} on Fashion-MNIST. On Wireless, the lower overall $\rho$ reflects class-level attribution shifts rather than poor within-class ordering ($\rho=0.760$--$0.971$; Appendix~\ref{app:wireless}). Because \textsc{SCALE-M1} avoids second-order curvature calculations that can occasionally increase RMSE (Appendices~\ref{app:benchmark} and~\ref{app:frozen}), we adopt it as our default estimator below and in Sections~\ref{sec:node-scaling} and~\ref{sec:noisy-downstream}.

Every \textsc{SCALE} variant outperforms both influence baselines in RMSE and $\rho$ on all seven benchmarks (Table~\ref{tab:accuracy-time}, top). Relative to Largest-S, \textsc{SCALE-M1} lowers RMSE by $2.3\times$ to $15.7\times$, showing that single-fit extrapolation misses diminishing marginal returns across coalition sizes. At the original M1 timing budgets, \textsc{SCALE-M1} lowers RMSE relative to All-S by $4.1\times$ to $15.8\times$ on the smaller tasks and by $177\times$ to $323\times$ on Digits, CIFAR-10, and Fashion-MNIST, where small-coalition influence steps overshoot and few coalitions fit within the budget (additional matched-time budgets appear in Appendix~\ref{app:alls}).

Table~\ref{tab:accuracy-time} (bottom) reports the first tested budget at which each sampler matches the mean RMSE target. The speedup row compares \textsc{SCALE-M1} with the fastest matched standard baseline on each dataset. Appendix~\ref{app:permutation-budgets} also reports calibrated-budget binary MC comparisons.

\subsection{Scaling with Quadrature Nodes}\label{sec:node-scaling}
\begin{figure}[ht]
\centering
\begin{subfigure}[t]{.49\columnwidth}
    \centering
    \includegraphics[width=\linewidth]{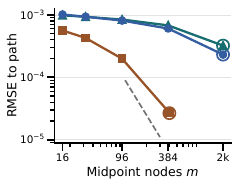}
    \caption{Quadrature error}\label{fig:nodes-path}
\end{subfigure}\hfill
\begin{subfigure}[t]{.49\columnwidth}
    \centering
    \includegraphics[width=\linewidth]{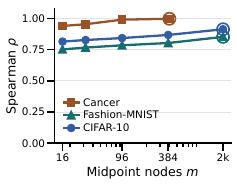}
    \caption{Rank correlation}\label{fig:nodes-rank}
\end{subfigure}

\caption{\textsc{SCALE-M1} with $m$ uniform midpoints evaluated against the continuous path (a) and the discrete MC reference (b). Rings mark $m=n$, and the dashed line in (a) shows the $m^{-2}$ reference slope.}
\label{fig:nodes}
\end{figure}

To isolate the quadrature error in Proposition~\ref{prop:path_error}, Figure~\ref{fig:nodes}(a) evaluates uniform midpoint estimates $\hat{\boldsymbol{\phi}}^{\mathrm{M1},m}$ of \textsc{SCALE-M1} against a high-precision numerical approximation of $\hat{\boldsymbol{\phi}}^{\mathrm{M1},\infty}$ on Cancer, Fashion-MNIST, and CIFAR-10. Increasing $m$ steadily reduces quadrature error on every task: Cancer approaches the $m^{-2}$ asymptotic rate as $m$ nears $n$, whereas CIFAR-10 and Fashion-MNIST decay more gradually in the pre-asymptotic regime due to stronger curvature near $t\approx 0$. Figure~\ref{fig:all-nodes-mc} in Appendix~\ref{app:nodes} shows how RMSE against the discrete MC reference varies with $m$ on all seven benchmarks.

Figure~\ref{fig:nodes}(b) further highlights a practical distinction between pointwise quadrature accuracy and rank preservation against the discrete MC reference. Although accurate pointwise recovery on larger tasks still benefits from dense grids, sample rankings stabilize much earlier: at just $m=16$, \textsc{SCALE-M1} already achieves $\rho=0.939$ on Cancer, $0.814$ on CIFAR-10, and $0.751$ on Fashion-MNIST, compared with $0.996$, $0.913$, and $0.852$ at $m=n$. Coarse midpoint grids ($m \ll n$) therefore preserve sample ordering at a small fraction of the full runtime, motivating our tight-budget downstream evaluation in Section~\ref{sec:noisy-downstream}.

\subsection{Downstream Valuation}\label{sec:noisy-downstream}
\begin{figure}[ht]
\centering
\begin{subfigure}[t]{.49\columnwidth}
    \centering
    \includegraphics[width=\linewidth]{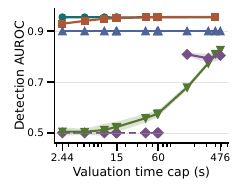}
    \caption{Label detection}\label{fig:budget-detection}
\end{subfigure}\hfill
\begin{subfigure}[t]{.49\columnwidth}
    \centering
    \includegraphics[width=\linewidth]{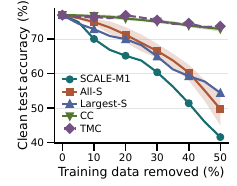}
    \caption{Highest values first}\label{fig:budget-removal}
\end{subfigure}

\caption{Noisy CIFAR-10: (a) detection AUROC vs.\ budget and (b) top-valued removal at $2.44\,\mathrm{s}$. Bands show $\pm 1$ SD over ten seeds; dashed TMC uses a random fallback.}
\label{fig:budget}
\end{figure}

To test rank-driven utility under tight budgets, we flip $400$ of $2{,}000$ CIFAR-10 training labels and train a small MLP on frozen features, using Gauss--Newton curvature approximations for \textsc{SCALE-M1}, All-S, and Largest-S (Appendix~\ref{app:exp_details}). All methods rank points by clean validation utility on the same corrupted split.

With $m=16$ midpoints, \textsc{SCALE-M1} cuts runtime by $165\times$ relative to $m=2{,}000$, from $402\,\mathrm{s}$ to $2.44\,\mathrm{s}$, while retaining $\rho > 0.9999$ with the full $m=n$ ranking. Both settings achieve $0.955$ detection AUROC and recover $318$ of the $400$ flipped labels in the bottom quintile. In Figure~\ref{fig:budget}\subref{fig:budget-detection}, \textsc{SCALE-M1} outperforms all ten All-S seeds at $2.44\,\mathrm{s}$, where All-S averages $0.930$, and stays ahead through $15\,\mathrm{s}$; All-S requires nearly $40\,\mathrm{s}$ to match \textsc{SCALE-M1} and remains virtually tied at $60\,\mathrm{s}$. Largest-S finishes in $0.91\,\mathrm{s}$ from a single full-data fit but plateaus at $0.900$ AUROC. Sampling baselines lag far behind: CC stays near random at $2.44\,\mathrm{s}$ and reaches only $0.827$ AUROC at $476\,\mathrm{s}$, while TMC fails to finish a single permutation by $60\,\mathrm{s}$ and reaches $0.805$ at $476\,\mathrm{s}$.

Figure~\ref{fig:budget}\subref{fig:budget-removal} evaluates top-end ranking at the $2.44\,\mathrm{s}$ budget. Removing the highest-valued $20\%$ of training points drops clean test accuracy from $76.90\%$ to $65.15\%$ under \textsc{SCALE-M1}, compared with $69.95\%$ under Largest-S and $71.25\%$ on average under All-S, while CC and TMC remain near the baseline. The gap widens at higher removal fractions. Complete removal curves in both directions appear in Figure~\ref{fig:deletion-grid} of Appendix~\ref{app:nodes}.

\section{Conclusion}
In this paper, we proposed \textsc{SCALE}, a framework for efficient estimation of retraining-based Data Shapley. By constructing shared reference models at different coalition sizes, \textsc{SCALE} approximates coalition utilities or marginal contributions via local expansions. The polynomial structure of these approximations allows us to compute their expectations analytically without coalition sampling or per-coalition retraining. Our theoretical analysis further characterizes how local approximation errors propagate to Shapley estimates and connects our first-order marginal estimator to a path integral whose resolution can be chosen independently of the dataset size. Experiments on binary and multiclass classification tasks demonstrate that \textsc{SCALE} delivers accurate Data Shapley estimates while substantially reducing computational cost. Developing more scalable curvature approximations and non-convex theoretical guarantees for larger deep networks remains an important direction for future work.

\section*{Impact Statement}
A data value depends on the validation population, feature representation and training objective. A payment or removal policy based on these values could systematically disadvantage training data points from groups underrepresented in validation. Exact allocation of the total gain alone gives no assurance about the accuracy of an individual's assigned share.

\section*{AI Disclosure Statement}

\bibliography{references}
\bibliographystyle{icml2027}
\appendix
\onecolumn
\section{Extended Related Work}\label{app:related}

\paragraph{Sampling marginal contributions.}
\citet{ds} estimate Data Shapley by sampling arrival orders and introduce truncation to reduce the number of prefix evaluations. A sampled ordering gives one marginal gain per training data point, with each gain tied to a particular predecessor set. \citet{jia} study several ways to lower the cost of valuation. Their All-S Influence heuristic uses the fitted parameters and training curvature of a predecessor coalition to approximate the parameter change produced by adding one training data point. In our binary comparison, this lets multiple candidate additions share one coalition fit. \textsc{SCALE-U1} shares computation at a different level: all coalitions of size $k$ use the same expansion, and the inclusion probabilities at sizes $k$ and $k+1$ determine the average marginal. All-S Influence therefore incurs sampling variability across coalitions. For \textsc{SCALE-U1}, error arises when the expansion misestimates the utility difference associated with a training data point's membership.

\paragraph{Weighting coalition sizes.}
Beta Shapley organizes data values through size-specific marginal contributions and varies their weights to address noise in valuation \citep{beta}. Changing these weights can change a training data point's target value even when every coalition utility is known exactly. In our setting the outer average in Equation~\eqref{eq:sv} always assigns weight $1/n$ to each predecessor size. Within each size, the weighted reference fit supplies the derivatives and the inclusion probabilities determine the allocation. This distinction matters when interpreting error against a permutation reference for ordinary Shapley.

\paragraph{Differentiating a weighted fit.}
The infinitesimal jackknife differentiates a fitted estimator with respect to training weights to approximate refits under perturbations \citep{ij}. Its higher-order extension develops Taylor expansions for implicitly defined estimators beyond the linear term \citep{hoij}. Our Taylor expansions use this sensitivity in the composite function mapping training weights to held-out utility. The additional step is to assign each binary vertex to its size-specific expansion and compute the Shapley allocation of that discrete game. Accurate parameter or utility approximations for selected perturbations and accurate allocations probe different errors: only the contrast between inclusion and exclusion errors at each interior size enters a training data point's allocation.

\paragraph{Continuous and discrete attribution.}
Integrated gradients assigns coordinate contributions by integrating derivatives along a path from a baseline to an input \citep{ig}. Here the coordinates are training weights, the endpoints are the empty and full datasets, and the scalar output is validation utility after optimization. A second diagonal integral arises from Owen's multilinear extension \citep{owen1972}. At fractional weights it evaluates expected utility under independent Bernoulli membership, averaging over discrete retrained models. Our weighted training objective instead fits a single model at those fractional weights. Both constructions agree on binary coalitions and allocate the same endpoint gain under exact integration. Their coordinate gradients in the interior can yield different shares, which accounts for the extension-dependent term in Equation~\eqref{eq:path_error}.

\section{Proofs and Curvature Computation}
\label{app:proofs}
\subsection{Proof of Proposition~\ref{prop:size_allocation}}\label{app:proof-size}
Fix $i$. Let $A_k$ and $D_k$ be the conditional means of $f(S)$ over size-$k$ coalitions containing and excluding $i$, respectively, whenever the conditioning event is possible. In particular $A_n=f(N)$ and $D_0=f(\varnothing)$. Adding $i$ maps the uniform size-$k$ subsets excluding $i$ bijectively to the uniform size-$(k+1)$ subsets containing $i$. Thus the size-$k$ mean marginal contribution for game $f$, obtained by substituting $f$ for $v$ in Equation~\eqref{eq:sv}, is $A_{k+1}-D_k$. Regrouping gives
\[
 n\phi_i(f)=\sum_{k=0}^{n-1}(A_{k+1}-D_k)
 = A_n-D_0+\sum_{k=1}^{n-1}(A_k-D_k).
\]
The interior differences are $C_{i,k}(f)$, which proves Equation~\eqref{eq:size_contrast}, including the empty interior sum when $n=1$.

\subsection{Proof of Proposition~\ref{prop:analytical_utility}}\label{app:proof-allocation}
Both Taylor games agree with $v$ at the endpoints. Fix an interior size $k$. Conditioning first on inclusion of $i$ and then on exclusion changes its mean indicator by one. For any $j\ne i$, the corresponding difference is $\frac{k-1}{n-1}-\frac{k}{n-1}=-\frac{1}{n-1}$. Hence,
\[
 C_{i,k}(\tilde v^{\mathrm{U1}})=a_{i,k}^{\mathrm{U}}-\frac{1}{n-1}\sum_{j\ne i}a_{j,k}^{\mathrm{U}}
 =\frac{n}{n-1}(a_{i,k}^{\mathrm{U}}-\bar a_k^{\mathrm{U}}).
\]
Inserting this contrast into Equation~\eqref{eq:size_contrast} gives Equation~\eqref{eq:scale_u1}.

For $n>2$, write $\mathbf{z}=\one_S$, $\mathcal B=PB_k^{\mathrm{U}}P$, $d_{i,k}=\mathcal B_{ii}$, and $T_k=\mathrm{tr}(\mathcal B)=n\bar d_k$. Let $\mathbf{u}_S=\mathbf{z}-\bar{\mathbf{s}}_k^{\mathrm{U}}$. Since $\mathbf{z}^\top\one=k$, we have $P\mathbf{z}=\mathbf{z}-\frac{k}{n}\one=\mathbf{u}_S$, so the unscaled quadratic is $Q_k(S)=\mathbf{u}_S^\top B_k^{\mathrm{U}} \mathbf{u}_S=\mathbf{z}^\top \mathcal B \mathbf{z}$. The rows of $\mathcal B$ sum to zero. Thus, $\sum_{j\ne i}\mathcal B_{ij}=-d_{i,k}$, and the sum over ordered off-diagonal pairs omitting $i$ is $2d_{i,k}-T_k$. Given $z_i=b\in\{0,1\}$, the other $n-1$ training data points contribute $k-b$ members. Their conditional inclusion probabilities $p_b$ and $h_b$ are given in Equations~\eqref{eq:first_moment} and~\eqref{eq:second_moment}.
Separating the diagonal, the pairs involving $i$, and the remaining pairs yields
\[
 \E[Q_k(S)\mid |S|=k,z_i=b]=b d_{i,k}-2bp_b d_{i,k}+p_b(T_k-d_{i,k})+h_b(2d_{i,k}-T_k).
\]
Write $\Delta p=p_1-p_0=-\frac{1}{n-1}$ and $\Delta h=h_1-h_0=-\frac{2(k-1)}{(n-1)(n-2)}$. Subtraction now gives
\begin{align*}
 C_{i,k}(Q_k)&=(1-2p_1-\Delta p+2\Delta h)d_{i,k}+(\Delta p-\Delta h)T_k\\
 &=\frac{n-2k}{(n-1)(n-2)}(n d_{i,k}-T_k).
\end{align*}
Multiplying by the Taylor coefficient $\frac{1}{2}$ and the size weight $\frac{1}{n}$, then summing over $k$, proves Equation~\eqref{eq:scale_u2}.

For $n=2$, the two singleton displacements are opposites, so their quadratic terms are equal and their contrast vanishes. For $n=1$, only the endpoints enter. Finally, for each Taylor game the marginal gains along every permutation telescope to its endpoint difference, which equals $\Delta v$. Averaging over permutations proves efficiency for both orders.

\subsection{Proof of Proposition~\ref{prop:shapley_error}}\label{app:proof-error}
Fix $r\in\{1,2\}$ and $i\in N$. Apply Proposition~\ref{prop:size_allocation} to $\tilde v^{\mathrm{U}r}$ and $v$ and subtract. By linearity of the inclusion contrast,
\[
\hat{\phi}_i^{\mathrm{U}r}-\phi_i(v)
=\frac{e^{\mathrm{U}r}(N)-e^{\mathrm{U}r}(\varnothing)}{n}
+\frac{1}{n}\sum_{k=1}^{n-1}C_{i,k}(e^{\mathrm{U}r}).
\]
At the empty and full coalitions, the membership vectors coincide with the respective Taylor centers $\bar{\mathbf{s}}_0^{\mathrm{U}}=\mathbf{0}$ and $\bar{\mathbf{s}}_n^{\mathrm{U}}=\one$. Both Taylor approximations therefore agree with $F$ at these endpoints. The endpoint errors vanish, giving Equation~\eqref{eq:shapley_error}.

For an interior size $1\le k\le n-1$, draw $S$ uniformly from the size-$k$ coalitions. The inclusion indicator $z_i=(\one_S)_i$ has mean $p_k=\frac{k}{n}$. Let $A_k$ and $D_k$ be the conditional means of $e^{\mathrm{U}r}(S)$ given $|S|=k$ and $z_i=1$ or $z_i=0$, respectively. Then $\E[e^{\mathrm{U}r}(S)z_i\mid |S|=k]=p_k A_k$, while $\E[e^{\mathrm{U}r}(S)\mid |S|=k]=p_k A_k+(1-p_k)D_k$. Thus,
\begin{align*}
\operatorname{Cov}(e^{\mathrm{U}r}(S),z_i\mid |S|=k)
&=p_k A_k-p_k\bigl(p_k A_k+(1-p_k)D_k\bigr)\\
&=p_k(1-p_k)(A_k-D_k)
=p_k(1-p_k)C_{i,k}(e^{\mathrm{U}r}).
\end{align*}
Since $0<p_k<1$ at every interior size, division by $p_k(1-p_k)$ gives the stated covariance identity.

\subsection{Proof of Proposition~\ref{prop:analytical_marginal}}\label{app:proof-analytical-marginal}
Fix a training data point $i$ and a predecessor size $k\in\{0,\ldots,n-1\}$. For \textsc{SCALE-M1}, the approximation to $\partial_i F(\mathbf{X}_{i,k})$ is constant at $a_{i,k}^{\mathrm{M}}$. Its expectation is therefore $\hat{\mu}_{i,k}^{\mathrm{M1}}=a_{i,k}^{\mathrm{M}}$. Averaging over $k$ in Equation~\eqref{eq:sv} gives the stated first-order estimator.

For \textsc{SCALE-M2}, taking the expectation of the linear Taylor approximation gives
\[
\hat{\mu}_{i,k}^{\mathrm{M2}}
=a_{i,k}^{\mathrm{M}}+\mathbf{e}_i^\top B_k^{\mathrm{M}}\bigl(\E[\mathbf{X}_{i,k}]-\bar{\mathbf{s}}_k^{\mathrm{M}}\bigr).
\]
Assume $n>1$. The $i$th coordinate of $\mathbf{X}_{i,k}$ is $\tau$, with mean $\frac{1}{2}$. Each other coordinate is an inclusion indicator for a uniform $k$-subset of the remaining $n-1$ data points, with mean $\frac{k}{n-1}$. Since $\bar{\mathbf{s}}_k^{\mathrm{M}}=t_k\mathbf{1}$ and $nt_k=k+\frac{1}{2}$, for every $j\neq i$ we have
\[
\E[(\mathbf{X}_{i,k})_j]-t_k
=\frac{k}{n-1}-t_k
=-\frac{1}{n-1}\left(\frac{1}{2}-t_k\right).
\]
Separating the diagonal entry from the other entries of row $i$ of $B_k^{\mathrm{M}}$ gives
\begin{align*}
\delta_{i,k}
&=\mathbf{e}_i^\top B_k^{\mathrm{M}}\bigl(\E[\mathbf{X}_{i,k}]-\bar{\mathbf{s}}_k^{\mathrm{M}}\bigr)\\
&=(B_k^{\mathrm{M}})_{ii}\left(\frac{1}{2}-t_k\right)
  +\sum_{j\neq i}(B_k^{\mathrm{M}})_{ij}\left(\frac{k}{n-1}-t_k\right)\\
&=\frac{n-2k-1}{2n}
  \left((B_k^{\mathrm{M}})_{ii}-\frac{1}{n-1}\sum_{j\neq i}(B_k^{\mathrm{M}})_{ij}\right).
\end{align*}
Substituting $\hat{\mu}_{i,k}^{\mathrm{M2}}=a_{i,k}^{\mathrm{M}}+\delta_{i,k}$ into Equation~\eqref{eq:sv} yields
\[
\hat{\phi}_i^{\mathrm{M2}}=\hat{\phi}_i^{\mathrm{M1}}+\frac{1}{n}\sum_{k=0}^{n-1}\delta_{i,k}.
\]

\subsection{Proof of Proposition~\ref{prop:m2_error}}\label{app:proof-m2}
Fix $i\in N$, $k\in\{0,\ldots,n-1\}$, and $r\in\{1,2\}$, with $n>1$ for $r=2$. We use the estimators of Proposition~\ref{prop:analytical_marginal}, with the full curvature correction for \textsc{SCALE-M2}. The first- and second-order Taylor polynomials of $F$ at the marginal reference point are
\begin{align*}
\tilde q_k^{(1)}(\mathbf{x})
&=F(\bar{\mathbf{s}}_k^{\mathrm{M}})
  +(\mathbf{a}_k^{\mathrm{M}})^\top(\mathbf{x}-\bar{\mathbf{s}}_k^{\mathrm{M}}),\\
\tilde q_k^{(2)}(\mathbf{x})
&=\tilde q_k^{(1)}(\mathbf{x})
  +\tfrac12(\mathbf{x}-\bar{\mathbf{s}}_k^{\mathrm{M}})^\top
    B_k^{\mathrm{M}}(\mathbf{x}-\bar{\mathbf{s}}_k^{\mathrm{M}}).
\end{align*}
Write $R_k^{(r)}(\mathbf{x})=F(\mathbf{x})-\tilde q_k^{(r)}(\mathbf{x})$. Differentiating the polynomials gives
\begin{align*}
\partial_i\tilde q_k^{(1)}(\mathbf{x}) &= a_{i,k}^{\mathrm{M}},\\
\partial_i\tilde q_k^{(2)}(\mathbf{x}) &= a_{i,k}^{\mathrm{M}}
  +\mathbf{e}_i^\top B_k^{\mathrm{M}}(\mathbf{x}-\bar{\mathbf{s}}_k^{\mathrm{M}}).
\end{align*}
These are the two local approximations in Section~\ref{sec:marginal_approx}. Conditional on the predecessor coalition $S_k^{-i}$, the insertion weight $\tau$ is uniform on $[0,1]$. Integrating along the insertion path and applying the fundamental theorem of calculus gives
\begin{align*}
\hat{\mu}_{i,k}^{\mathrm{M}r}
&=\E[\partial_i\tilde q_k^{(r)}(\mathbf{X}_{i,k})]\\
&=\E_{S_k^{-i}}\!\left[\int_0^1
   \partial_i\tilde q_k^{(r)}(\one_{S_k^{-i}}+\tau\mathbf{e}_i)\,d\tau\right]\\
&=\E_{S_k^{-i}}\!\left[\tilde q_k^{(r)}(\one_{S_k^{-i}}+\mathbf{e}_i)
                       -\tilde q_k^{(r)}(\one_{S_k^{-i}})\right].
\end{align*}
The true mean marginal $\mu_{i,k}$ is the same expected increment evaluated with $F$. Substituting $\tilde q_k^{(r)}=F-R_k^{(r)}$ therefore gives
\[
\hat{\mu}_{i,k}^{\mathrm{M}r}-\mu_{i,k}
=\E_{S_k^{-i}}\!\left[R_k^{(r)}(\one_{S_k^{-i}})
                     -R_k^{(r)}(\one_{S_k^{-i}}+\mathbf{e}_i)\right].
\]
Averaging over $k$ as in Equation~\eqref{eq:sv} proves Equation~\eqref{eq:m2_error}.

If $F$ is quadratic, $R_k^{(2)}$ vanishes identically, so \textsc{SCALE-M2} is exact for $n>1$. Its Hessian $B_k^{\mathrm{M}}$ is constant across $k$. Thus, the only size-dependent factor in $\delta_{i,k}$ is $(n-2k-1)/(2n)$, whose sum over $k=0,\ldots,n-1$ is zero. Equation~\eqref{eq:scale_m2} then gives $\hat{\phi}_i^{\mathrm{M1}}=\hat{\phi}_i^{\mathrm{M2}}=\phi_i(v)$. For $n=1$, \textsc{SCALE-M1} integrates the affine derivative of a quadratic exactly with its single midpoint.

\subsection{Proof of Proposition~\ref{prop:path_error}}\label{app:proof-path}
Conditioning on the Bernoulli indicator of $i$ in the multilinear extension $M$ gives
\[
\partial_i M(t\one)=\sum_{S\subseteq N\setminus\{i\}}
t^{|S|}(1-t)^{n-1-|S|}\Delta_i v(S).
\]
For $|S|=k$, the integral of its coefficient is
\[
\int_0^1 t^k(1-t)^{n-1-k}\,dt=\frac{k!(n-1-k)!}{n!},
\]
the probability that $S$ is the predecessor set of $i$ in a uniform permutation. Hence, $\int_0^1\partial_iM(t\one)\,dt=\phi_i(v)$~\citep{owen1972}. Adding and subtracting $\hat{\phi}_i^{\mathrm{M1},\infty}=\int_0^1 a_i(t)\,dt$ yields Equation~\eqref{eq:path_error},
\[
\hat{\phi}_i^{\mathrm{M1},m}-\phi_i(v)
=\hat{\phi}_i^{\mathrm{M1},m}-\hat{\phi}_i^{\mathrm{M1},\infty}
 +\int_0^1\bigl[a_i(t)-\partial_i M(t\one)\bigr]\,dt.
\]

Assume $a_i$ is twice continuously differentiable on $[0,1]$. On each interval of width $h=1/m$ and midpoint $c$, Taylor's theorem gives
\[
\bigl|a_i(t)-a_i(c)-a_i'(c)(t-c)\bigr|
\leq \tfrac12\sup_{u\in[0,1]}|a_i''(u)|\,(t-c)^2.
\]
The linear term integrates to zero on the interval, and $\int_{c-h/2}^{c+h/2}(t-c)^2\,dt=h^3/12$. The local midpoint error is therefore at most $(h^3/24)\sup_{u\in[0,1]}|a_i''(u)|$. Summing over the $m$ intervals gives
\[
\bigl|\hat{\phi}_i^{\mathrm{M1},m}-\hat{\phi}_i^{\mathrm{M1},\infty}\bigr|
\leq\frac{1}{24m^2}\sup_{u\in[0,1]}|a_i''(u)|.
\]

\subsection{Computing the Weight Hessian}\label{app:moments}
Fix $\mathbf{s}$ and evaluate all parameter derivatives at $\boldsymbol{\theta}=\boldsymbol{\theta}(\mathbf{s})$. Write $H=H(\mathbf{s})$, $H_i=\nabla_{\boldsymbol{\theta}}^2\ell_i(\boldsymbol{\theta})$, and $\mathbf{D}_i=\partial\boldsymbol{\theta}(\mathbf{s})/\partial s_i$. Differentiating the stationarity condition $\nabla_{\boldsymbol{\theta}} L(\boldsymbol{\theta}(\mathbf{s}),\mathbf{s})=\mathbf{0}$ with respect to $s_i$ gives $H\mathbf{D}_i+\mathbf{g}_i(\boldsymbol{\theta})=\mathbf{0}$. Now differentiate this identity with respect to $s_j$. Since $L$ is affine in the weights, the total derivative of $H$ is $H_j+\nabla_{\boldsymbol{\theta}}^3 L[\mathbf{D}_j]$, and the derivative of $\mathbf{g}_i(\boldsymbol{\theta})$ is $H_i\mathbf{D}_j$. Solving for the mixed derivative gives
\[
\frac{\partial^2\boldsymbol{\theta}(\mathbf{s})}{\partial s_j\,\partial s_i}
=-H^{-1}\!\left(H_i\mathbf{D}_j+H_j\mathbf{D}_i+\nabla_{\boldsymbol{\theta}}^3 L[\mathbf{D}_i,\mathbf{D}_j]\right).
\]
Here brackets contract the third derivative in one parameter index per argument. Thus, $\nabla_{\boldsymbol{\theta}}^3 L[\mathbf{D}_j]$ is a matrix and $\nabla_{\boldsymbol{\theta}}^3 L[\mathbf{D}_i,\mathbf{D}_j]$ is a vector.

Applying the chain rule to $F(\mathbf{s})=U(\boldsymbol{\theta}(\mathbf{s}))$ gives
\[
B_{ij}(\mathbf{s})=\mathbf{D}_i^\top\nabla_{\boldsymbol{\theta}}^2 U\,\mathbf{D}_j
+\nabla_{\boldsymbol{\theta}} U^\top\frac{\partial^2\boldsymbol{\theta}(\mathbf{s})}{\partial s_j\,\partial s_i}.
\]
Let $H\mathbf{h}=\nabla_{\boldsymbol{\theta}} U$, $\mathbf{G}_i=H_i \mathbf{h}$, and $J=\nabla_{\boldsymbol{\theta}}^2 U-\nabla_{\boldsymbol{\theta}}^3 L[\mathbf{h}]$. Since $H$ is symmetric and the third derivative is symmetric in its parameter indices, $\mathbf{h}^\top\nabla_{\boldsymbol{\theta}}^3 L[\mathbf{D}_i,\mathbf{D}_j]=\mathbf{D}_i^\top(\nabla_{\boldsymbol{\theta}}^3 L[\mathbf{h}])\mathbf{D}_j$. Substitution gives $B_{ij}(\mathbf{s})=\mathbf{D}_i^\top J\mathbf{D}_j-\mathbf{G}_i^\top \mathbf{D}_j-\mathbf{D}_i^\top \mathbf{G}_j$. Stacking $\mathbf{D}_i^\top$ and $\mathbf{G}_i^\top$ as the rows of $D_{\boldsymbol{\theta}},G\in\mathbb{R}^{n\times d}$ yields
\[
B(\mathbf{s})=D_{\boldsymbol{\theta}} JD_{\boldsymbol{\theta}}^\top-GD_{\boldsymbol{\theta}}^\top-D_{\boldsymbol{\theta}} G^\top.
\]
At the utility center this is $B(\bar{\mathbf{s}}_k^{\mathrm{U}})=B_k^{\mathrm{U}}$, and at the marginal center it is $B(\bar{\mathbf{s}}_k^{\mathrm{M}})=B_k^{\mathrm{M}}$. The row sums and diagonal are
\begin{align*}
B(\mathbf{s})\one &= D_{\boldsymbol{\theta}} J(D_{\boldsymbol{\theta}}^\top\one)-G(D_{\boldsymbol{\theta}}^\top\one)-D_{\boldsymbol{\theta}}(G^\top\one),\\
B_{ii}(\mathbf{s}) &= \mathbf{D}_i^\top J\mathbf{D}_i-2\mathbf{G}_i^\top \mathbf{D}_i .
\end{align*}
For the utility estimator, expanding $P=I-\frac{1}{n}\one\one^\top$ and using the symmetry of $B_k^{\mathrm{U}}$ gives
\[
d_{i,k}=(P B_k^{\mathrm{U}}P)_{ii}
=(B_k^{\mathrm{U}})_{ii}-\frac{2}{n}(B_k^{\mathrm{U}}\one)_i
+\frac{1}{n^2}\one^\top B_k^{\mathrm{U}}\one.
\]
For the marginal estimator, the off-diagonal sum in $\delta_{i,k}$ is $\sum_{j\ne i}(B_k^{\mathrm{M}})_{ij}=(B_k^{\mathrm{M}}\one)_i-(B_k^{\mathrm{M}})_{ii}$.
Given $D_{\boldsymbol{\theta}}$, $G$, and $J$, the row sums cost $O(nd+d^2)$ by evaluating the parenthesized products first. For all diagonal entries, forming $D_{\boldsymbol{\theta}} J$ costs $O(nd^2)$ and the remaining rowwise inner products cost $O(nd)$. These contractions require no $n\times n$ array. The $n$ solves for $\mathbf{D}_i=-H^{-1}\mathbf{g}_i(\boldsymbol{\theta})$ also cost $O(nd^2)$ once $H$ has been factored.

\section{Experimental Details and Evaluation Protocol}\label{app:exp_details}
\paragraph{Experimental environment.}
The benchmark server has two Intel Xeon Platinum 8383C processors (40 physical cores per processor, 2.70\,GHz) and 768\,GiB of RAM. Reported runtimes use one CPU core with a single BLAS thread. The software environment runs Ubuntu 22.04.5 LTS and Python 3.13.2 with NumPy 2.2.4, SciPy 1.15.2, scikit-learn 1.6.1, and Numba 0.67.0. Frozen image features are extracted with the CPU builds of PyTorch 2.8.0 and torchvision 0.23.0.

\paragraph{Retraining games.}
In Table~\ref{tab:game-splits}, each coalition refits a classifier on the same feature representation with a fixed quadratic penalty, including the intercept. Its utility is the reduction in mean validation cross-entropy from the zero model. For Breast Cancer and Diabetes, we standardize the original 30 and 8 features on the training split and use 12 random Fourier features (RBF bandwidth parameter $1/p$ for $p$ input features, seed 42) and a logistic head. Wine, Wireless, and Digits use standardized input features and a softmax head. The five splits hold out 30\% for validation. Cancer, Diabetes, and Wireless use class stratification with seed 42, Wine uses seed 20261123, and Digits reuses the seed-42 parity-stratified split with the original ten labels. For CIFAR-10 and Fashion-MNIST, we sample 200 training and 50 validation images per class from the official training and test partitions, respectively (seed 42). A frozen ImageNet ResNet-18 produces 512 features. PCA fitted on the training features gives 32 unwhitened coordinates for the softmax head.
\begin{table}[!ht]\centering\small
\caption{Fixed benchmark splits and permutation references. Feature counts exclude the intercept. RMS SE is the root mean of the squared pointwise Monte Carlo standard errors.}\label{tab:game-splits}
\begin{tabular}{@{}lrrrrrrr@{}}
\toprule
Dataset & Train & Validation & Classes & Features & $\lambda$ & Permutations & RMS SE ($\times10^5$)\\
\midrule
Wine & 124 & 54 & 3 & 13 & 1 & 100,000 & 11.54\\
Cancer & 398 & 171 & 2 & 12 & 0.5 & 1,000,000 & 1.14\\
Diabetes & 537 & 231 & 2 & 12 & 0.5 & 1,000,000 & 0.94\\
Wireless & 1400 & 600 & 4 & 7 & 1 & 1,000,000 & 1.27\\
Digits & 1257 & 540 & 10 & 64 & 1 & 1,000,000 & 1.28\\
CIFAR-10 & 2000 & 500 & 10 & 32 & 1 & 1,000,000 & 1.04\\
Fashion-MNIST & 2000 & 500 & 10 & 32 & 1 & 1,000,000 & 1.18\\
\bottomrule
\end{tabular}
\end{table}

\paragraph{Accuracy and curvature.}
Each reference $\boldsymbol{\phi}_{\mathrm{MC}}$ averages marginal validation gains along random permutations. We use the final references in Table~\ref{tab:game-splits} except for the original ten-seed image All-S results, whose reference sizes are given in Appendix~\ref{app:alls}. For the residual vector $\mathbf{e}=\hat{\boldsymbol{\phi}}-\boldsymbol{\phi}_{\mathrm{MC}}$, we report $\mathrm{RMSE}=\|\mathbf{e}\|_2/\sqrt n$, relative error $\|\mathbf{e}\|_2/\|\boldsymbol{\phi}_{\mathrm{MC}}\|_2$, Pearson correlation between values, and Spearman correlation between ranks. These diagnostics describe one split. In \textsc{SCALE-U2}, $\alpha_k$ multiplies the quadratic term at the size-$k$ center; in \textsc{SCALE-M2} it multiplies $\delta_{i,k}$ at the midpoint. Both use the default $\alpha_k=\min\{k/(n-1),0.5\}$. The endpoints of the utility game remain exact. The columns labeled Uncapped in Table~\ref{tab:damping} use $\alpha_k=1$.

\paragraph{Baselines and timing.}
MC averages marginals over full permutations, whereas TMC uses a utility tolerance to truncate permutations \citep{ds}. Our TMC implementation requires six consecutive steps within tolerance. Both methods refit from zero. CC samples complementary coalitions, and CCN uses a variance pilot followed by Neyman allocation \citep{cc}. Both stages count toward the budget. In our implementations of CC \citep{cc} and OFA \citep{ofa}, we fill unobserved cells in sampled strata with the within-size mean. We also evaluate S-Diff \citep{diffmatrix}, Adalina \citep{adalina}, and Stratified SVARM \citep{svarm}. On all datasets, our Adalina variant subtracts the empirical mean utility of draws of the same coalition size at each checkpoint. It retains the original size probabilities, inclusion and exclusion weights, and total-draw denominator. For each sampler, the first common budget at which mean RMSE over seeds 42--44 reaches the full-resolution \textsc{SCALE-M1} target determines its reported time. Each seed runs on one physical core. Streaming estimators retain samples across checkpoints. In the continuous rerun on all seven datasets, the six samplers from CC through Stratified SVARM use cumulative checkpoints every 1,000 physical utility calls on Wine and every 10,000 on the other datasets, beginning at the first multiple covering all three initializations. S-Diff uses GreedyFill in the initial permutation order, rescanning skipped candidates and using seeded padding when the scan ends early. Timing includes initialization. For S-Diff, we repeat each seed at the first matching budget, compute the estimate and RMSE once at the end, and verify each seed's RMSE against its online result. Its reported time excludes the search for the matching budget. The other five continuous samplers include intermediate estimates and RMSE checks. CCN fixes its pilot minimum at two and retains previous allocations when rounding the Neyman quotas. Earlier fixed-budget runs time the matching budget independently. The timing panel uses the mean of the three seed runtimes. Searches are capped at $2{,}000$ times the measured M1 runtime per seed, with uncapped small-dataset follow-ups and uncapped searches for the six methods from CC through Stratified SVARM on Wine, Cancer and Diabetes.

The deterministic timings include cache construction, reference-model fits, and derivative solves. They exclude feature preparation, compilation, and MC reference generation. Table~\ref{tab:accuracy-time} uses the full-resolution dense M1 timing from the three-seed benchmark as its denominator. Table~\ref{tab:all-bench} reports the same timings for all four estimators: the median of three runs on Wine, Cancer, Diabetes, and Wireless, and one run on each remaining task. Appendix~\ref{app:alls} reports the original All-S accuracy budgets and a separate evaluation at the Table~\ref{tab:accuracy-time} runtime targets.

\paragraph{Downstream protocol.}
For Section~\ref{sec:noisy-downstream} we replace 400 labels uniformly without replacement, choosing each replacement uniformly from the other nine classes (seed 20261130). The 32--16--10 tanh MLP minimizes summed cross-entropy plus $50\|\boldsymbol{\theta}-\boldsymbol{\theta}_0\|^2$ from a common initialization (seed 42). Valuation uses 500 clean validation data points. Removal uses a disjoint set of 2,000 clean test data points. All three derivative methods use generalized Gauss--Newton curvature with unit damping. \textsc{SCALE-M1} uses matrix-free conjugate gradients with relative tolerance $10^{-5}$. All-S and Largest-S use a Cholesky factorization per fitted model and evaluate validation loss after each candidate addition or deletion, respectively. After ranking once per budget, we delete from either end in increments of 5\% and refit the MLP on the retained data. Refit and evaluation time are excluded from each valuation cap. The ten All-S seeds vary the estimator on the same corrupted data. We use the full-node GGN estimate to measure ranking stability on this task.

\section{Full-Resolution Benchmarks and Curvature Damping}\label{app:benchmark}
Table~\ref{tab:all-bench} separates absolute error, error relative to the reference norm, and rank agreement. For example, on CIFAR-10 the capped marginal correction reduces RMSE from $7.488$ to $6.865$ in table units and raises Spearman correlation from $0.913$ to $0.925$, while runtime increases from $37.16$ to $143.3$ seconds.
\begin{table}[!ht]\centering\small
\caption{Full-resolution \textsc{SCALE} results against the permutation references in Table~\ref{tab:game-splits}. Seconds are single-core wall times, with the median reported when there are three runs.}\label{tab:all-bench}
\begin{tabular}{@{}llrrrrrr@{}}
\toprule
Dataset & Estimator & RMSE ($\times10^4$) & Relative $\ell_2$ & Pearson & Spearman & Seconds & Runs\\
\midrule
Wine & \textsc{SCALE-U1} & 25.506 & 0.2391 & 0.9261 & 0.893 & 0.1129 & 3\\
 & \textsc{SCALE-U2} & 24.543 & 0.2301 & 0.9412 & 0.901 & 0.1602 & 3\\
 & \textsc{SCALE-M1} & 23.606 & 0.2213 & 0.9587 & 0.933 & 0.1373 & 3\\
 & \textsc{SCALE-M2} & 23.888 & 0.2240 & 0.9691 & 0.939 & 0.15 & 3\\
\addlinespace[2pt]
Cancer & \textsc{SCALE-U1} & 1.651 & 0.0713 & 0.9972 & 0.991 & 0.07186 & 3\\
 & \textsc{SCALE-U2} & 1.561 & 0.0674 & 0.9975 & 0.992 & 0.1493 & 3\\
 & \textsc{SCALE-M1} & 1.130 & 0.0488 & 0.9987 & 0.996 & 0.05933 & 3\\
 & \textsc{SCALE-M2} & 1.105 & 0.0477 & 0.9988 & 0.996 & 0.124 & 3\\
\addlinespace[2pt]
Diabetes & \textsc{SCALE-U1} & 1.648 & 0.1663 & 0.9856 & 0.975 & 0.1184 & 3\\
 & \textsc{SCALE-U2} & 1.567 & 0.1581 & 0.9871 & 0.978 & 0.2479 & 3\\
 & \textsc{SCALE-M1} & 0.697 & 0.0703 & 0.9975 & 0.996 & 0.1016 & 3\\
 & \textsc{SCALE-M2} & 0.687 & 0.0693 & 0.9977 & 0.996 & 0.2106 & 3\\
\addlinespace[2pt]
Wireless & \textsc{SCALE-U1} & 3.725 & 0.3560 & 0.5959 & 0.272 & 3.719 & 3\\
 & \textsc{SCALE-U2} & 3.701 & 0.3537 & 0.5998 & 0.274 & 6.884 & 3\\
 & \textsc{SCALE-M1} & 2.765 & 0.2642 & 0.7889 & 0.539 & 3.696 & 3\\
 & \textsc{SCALE-M2} & 2.751 & 0.2629 & 0.7924 & 0.541 & 6.498 & 3\\
\addlinespace[2pt]
Digits & \textsc{SCALE-U1} & 5.597 & 0.2740 & 0.8406 & 0.634 & 55.5 & 1\\
 & \textsc{SCALE-U2} & 5.367 & 0.2628 & 0.8639 & 0.668 & 157.6 & 1\\
 & \textsc{SCALE-M1} & 4.642 & 0.2273 & 0.8975 & 0.771 & 56.04 & 1\\
 & \textsc{SCALE-M2} & 4.568 & 0.2237 & 0.9111 & 0.797 & 158.7 & 1\\
\addlinespace[2pt]
CIFAR-10 & \textsc{SCALE-U1} & 7.989 & 0.3615 & 0.9250 & 0.879 & 36.81 & 1\\
 & \textsc{SCALE-U2} & 7.108 & 0.3217 & 0.9381 & 0.894 & 145.5 & 1\\
 & \textsc{SCALE-M1} & 7.488 & 0.3389 & 0.9405 & 0.913 & 37.16 & 1\\
 & \textsc{SCALE-M2} & 6.865 & 0.3106 & 0.9518 & 0.925 & 143.3 & 1\\
\addlinespace[2pt]
Fashion-MNIST & \textsc{SCALE-U1} & 7.539 & 0.3897 & 0.9021 & 0.815 & 36.37 & 1\\
 & \textsc{SCALE-U2} & 6.833 & 0.3532 & 0.9195 & 0.829 & 144.4 & 1\\
 & \textsc{SCALE-M1} & 7.408 & 0.3829 & 0.9202 & 0.852 & 37.69 & 1\\
 & \textsc{SCALE-M2} & 7.042 & 0.3640 & 0.9347 & 0.863 & 143.3 & 1\\
\bottomrule
\end{tabular}
\end{table}

\paragraph{Capping the quadratic correction.}
Table~\ref{tab:damping} holds the expansion points fixed and changes only the multiplier on the curvature term. Capping reduces RMSE in every available raw-to-capped comparison. On Digits, the reduction is more than twentyfold for both estimators. Compared with first order, however, the capped marginal correction slightly increases RMSE on Wine. The observed benefit depends on the size and direction of the correction after allocation.
\begin{table}[!ht]\centering\small
\caption{RMSE ($\times10^4$) for raw and capped second-order estimates. Raw marginal corrections were archived for five tasks.}\label{tab:damping}
\begin{tabular}{@{}lrrrr@{}}
\toprule
Dataset & Uncapped U2 & \textsc{SCALE-U2} & Uncapped M2 & \textsc{SCALE-M2}\\
\midrule
Wine & 179.847 & 24.543 & 337.498 & 23.888\\
Cancer & 2.821 & 1.561 & 10.219 & 1.105\\
Diabetes & 1.633 & 1.567 & 7.404 & 0.687\\
Wireless & 5.108 & 3.701 & 19.264 & 2.751\\
Digits & 120.262 & 5.367 & 327.301 & 4.568\\
CIFAR-10 & 104.916 & 7.108 & -- & 6.865\\
Fashion-MNIST & 115.480 & 6.833 & -- & 7.042\\
\bottomrule
\end{tabular}
\end{table}
\begin{figure}[!ht]\centering
\includegraphics[width=.88\textwidth]{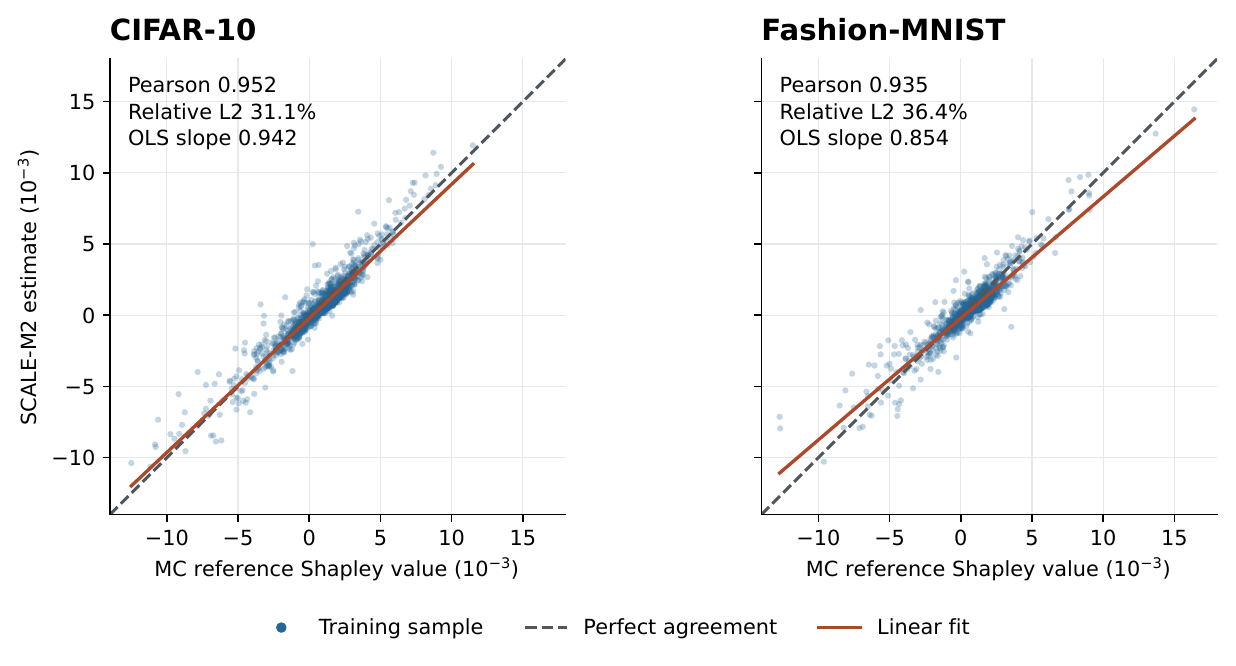}
\caption{Individual \textsc{SCALE-M2} estimates against permutation retraining on frozen image features. OLS slopes are $0.942$ on CIFAR-10 and $0.854$ on Fashion-MNIST. Pearson correlations of $0.952$ and $0.935$ coexist with relative errors of $31.1\%$ and $36.4\%$, respectively. Bottom-decile overlap is 174/200 and 170/200.}\label{fig:image-values}
\end{figure}

\section{Per-Class Attribution Error on Wireless}\label{app:wireless}
\begin{figure}[!ht]\centering
\includegraphics[width=.87\textwidth]{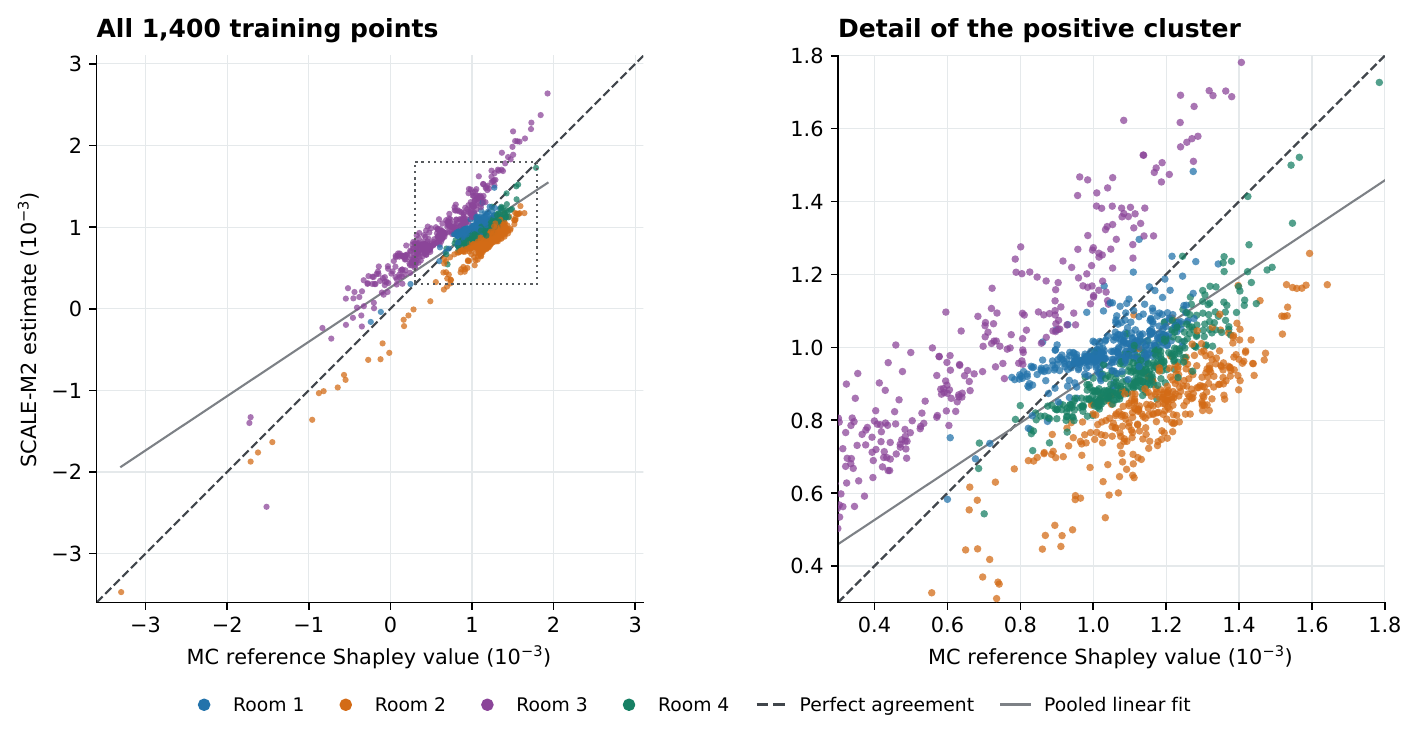}
\caption{Wireless \textsc{SCALE-M2} estimates by room, across the full range and in the dense positive-value region. Room membership explains $85.5\%$ of centered residual variance, measured by the fractional variance reduction after subtracting each room's mean signed error.}\label{fig:room-values}
\end{figure}

The four rooms each contribute 350 training and 150 validation data points. Figure~\ref{fig:room-values} shows that estimates for rooms 2 and 3 lie on opposite sides of the identity line despite strong within-room rank agreement. To locate this shift, Table~\ref{tab:room-errors} decomposes the signed error of \textsc{SCALE-M2} into three successive differences: continuous path versus discrete reference, uniform midpoint versus continuous path, and capped curvature versus midpoint. The first column of differences sums to zero across rooms up to numerical precision because both attributions allocate the total utility gain and the rooms have equal sizes. The midpoint and curvature differences have no such constraint. Room 3 receives more utility along the continuous path than under discrete retraining, while the other three rooms receive less.
\begin{table}[!ht]\centering\small
\caption{Within-room means on Wireless. Overbars denote averages over the 350 training data points in each room. Values, differences, and MC standard errors are reported on the same scale ($\times10^4$). $\rho$ is the within-room Spearman correlation of \textsc{SCALE-M2} with the reference.}\label{tab:room-errors}
\begin{tabular}{@{}rrrrrrrr@{}}
\toprule
Room & $\bar{\phi}_{\mathrm{MC}}$ & $\overline{\hat{\phi}}^{\mathrm{M1},\infty}-\bar{\phi}_{\mathrm{MC}}$ & $\overline{\hat{\phi}}^{\mathrm{M1}}-\overline{\hat{\phi}}^{\mathrm{M1},\infty}$ & $\overline{\hat{\phi}}^{\mathrm{M2}}-\overline{\hat{\phi}}^{\mathrm{M1}}$ & $\overline{\hat{\phi}}^{\mathrm{M2}}-\bar{\phi}_{\mathrm{MC}}$ & MC SE & $\rho$\\
\midrule
1 & 10.394 & -0.112 & -0.369 & -0.026 & -0.506 & 0.002 & 0.760\\
2 & 10.772 & -2.208 & -1.119 & -0.025 & -3.353 & 0.004 & 0.873\\
3 & 5.527 & 3.449 & -0.010 & -0.071 & 3.368 & 0.005 & 0.971\\
4 & 11.288 & -1.129 & -0.644 & -0.022 & -1.795 & 0.003 & 0.922\\
\bottomrule
\end{tabular}
\end{table}

\paragraph{Central ranks and tails.}
The middle half of the MC ranking has a median adjacent spacing of $2.78\times10^{-7}$. To test how repeatable these fine distinctions are, we split independent permutation blocks into two references of 500,000 permutations each. We select the central band and its adjacent pairs using only the first half. The second half reverses 347 of those 699 pairs, despite a global between-half correlation of $0.991$. Global tail agreement is asymmetric: at the 10\% cutoff, \textsc{SCALE-M2} recovers 106 of the reference's 140 lowest values and 48 of its 140 highest.
\begin{table}[!ht]\centering\small
\caption{Wireless rank diagnostics. Left: central-band and half-reference checks. Right: overlap of estimated and reference tails at matched cutoffs.}\label{tab:room-ranks}
\begin{tabular}{@{}lr@{}}\toprule
Diagnostic & Value\\\midrule
Reference interquartile range & $2.99\times10^{-4}$\\
Central-band Spearman (\textsc{SCALE-M2} vs. MC) & .114\\
Half-reference central adjacent reversals & 347/699 (49.6\%)\\
Half-reference bottom / top decile overlap & 139/140, 124/140\\\bottomrule
\end{tabular}\qquad
\begin{tabular}{@{}rrr@{}}\toprule
Cutoff & Bottom recall & Top recall\\\midrule
5\% & 55/70 & 21/70\\
10\% & 106/140 & 48/140\\
20\% & 193/280 & 125/280\\\bottomrule
\end{tabular}
\end{table}

\clearpage
\section{Additional Baselines and Exact Small-Scale Verification}
\subsection{Influence Baselines and Matched-Time Comparisons}\label{app:alls}
Largest-S Influence approximates the deletion of each training data point from the full-data optimum $\boldsymbol{\theta}_N$. We report the raw leave-one-out gain $U(\boldsymbol{\theta}_N)-U(\boldsymbol{\theta}_N+H_N^{-1}\mathbf{g}_i(\boldsymbol{\theta}_N))$, with $H_N=H(\one)$ and no rescaling of the gains. For All-S Influence, let $\boldsymbol{\theta}_S$ minimize the summed training loss on coalition $S$ with the same fixed quadratic penalty as \textsc{SCALE}. We apply the addition approximation in Section~4.5 of \citet{jia} in summed-loss coordinates. With $H_S=H(\one_S)=\lambda I+\sum_{j\in S}\nabla^2\ell_j(\boldsymbol{\theta}_S)$, the estimated gain for $i\notin S$ is
\[
 \widehat{\Delta}_i^{\mathrm{IF}}(S)=U\!\left(\boldsymbol{\theta}_S-H_S^{-1}\mathbf{g}_i(\boldsymbol{\theta}_S)\right)-U(\boldsymbol{\theta}_S).
\]
This convention absorbs the original average-loss Hessian's factor for the number of training data points into $H_S$. The binary log-odds coefficient uses $\lambda=0.5$, including the intercept. At $S=\varnothing$, $\boldsymbol{\theta}_S=\mathbf{0}$ and $H_S=\lambda I$. Each addition starts at the fitted predecessor optimum. The validation loss is evaluated at the predicted parameter vector with the same fixed features used for the reference.

To share the solve across candidate training data points, we draw a uniform coalition conditional on size $k$ and score each training data point outside the coalition. In a stratified block of $D$ draws, for each $j=0,\ldots,D-1$, we draw $u$ uniformly and independently from $[j/D,(j+1)/D)$ and set $k=\lfloor n u\rfloor$. For each training data point the draw contributes $n\,\widehat{\Delta}_i^{\mathrm{IF}}(S)/(n-k)$ when it is absent and zero otherwise. Conditional on $k$, absence has probability $(n-k)/n$ and the predecessor set given absence is uniform over size-$k$ sets excluding that training data point. Averaging the draws therefore targets the size-uniform mean of the influence-approximated marginal. This sampling implementation shares a fitted model and a Hessian factorization without sharing the hypothetical parameter updates.

\begin{table}[!ht]
\centering\small
\caption{Influence baselines. Times are single-core medians, RMSE is multiplied by $10^4$, and All-S metrics give the mean $\pm$ sample SD over ten seeds in (b) and three seeds in (a,c). $D$ counts completed predecessor draws per estimate.}
\label{tab:allstime}
\textit{(a) Binary comparisons at the three comparator times in Table~\ref{tab:accuracy-time}}\\[2pt]
\begin{tabular}{llrrrrr}\toprule
Dataset & Comparator & $D$ & Target ms & All-S ms & Comparator error & All-S error\\\midrule
Breast Cancer & \textsc{SCALE-M1} & 118 & 59.33 & 90.2 & 1.130 & 16.713 $\pm$ 5.180\\
 & \textsc{SCALE-U1} & 114 & 71.86 & 70.56 & 1.651 & 10.976 $\pm$ 1.492\\
 & \textsc{SCALE-U2} & 238 & 149.3 & 146.6 & 1.561 & 9.169 $\pm$ 1.830\\
Diabetes & \textsc{SCALE-M1} & 126 & 101.6 & 124.6 & 0.697 & 10.207 $\pm$ 5.435\\
 & \textsc{SCALE-U1} & 116 & 118.4 & 118 & 1.648 & 11.904 $\pm$ 7.664\\
 & \textsc{SCALE-U2} & 297 & 247.9 & 244.4 & 1.567 & 6.757 $\pm$ 1.413\\
\bottomrule\end{tabular}
\par\medskip
\textit{(b) Original M1 budgets used for the All-S accuracy row in Table~\ref{tab:accuracy-time}}\\[2pt]
\begin{tabular}{lrrrrr}\toprule
Dataset & M1 budget (s) & All-S time (s) & $D$ (range) & All-S RMSE & All-S $\rho$\\\midrule
Wine & 0.1384 & 0.1268 & 36--40 & 240.178 $\pm$ 82.261 & 0.779 $\pm$ 0.113\\
Breast Cancer & 0.0545 & 0.05363 & 108 & 15.169 $\pm$ 5.342 & 0.819 $\pm$ 0.100\\
Diabetes & 0.09209 & 0.09404 & 114 & 11.046 $\pm$ 5.387 & 0.826 $\pm$ 0.093\\
Wireless & 4.393 & 4.27 & 72--80 & 11.238 $\pm$ 3.591 & 0.209 $\pm$ 0.266\\
Digits & 71.78 & 71.47 & 296--328 & 821.627 $\pm$ 95.635 & 0.562 $\pm$ 0.031\\
CIFAR-10 & 52.97 & 52.54 & 308--348 & 2416.155 $\pm$ 450.517 & 0.244 $\pm$ 0.025\\
Fashion-MNIST & 52.67 & 52.29 & 296--336 & 2153.365 $\pm$ 379.814 & 0.258 $\pm$ 0.022\\
\bottomrule\end{tabular}
\par\medskip
\textit{(c) All-S Influence at the current Table~\ref{tab:accuracy-time} runtime targets}\\[2pt]
\begin{tabular}{lrrrrr}\toprule
Dataset & M1 target (s) & All-S time (s) & $D$ (range) & All-S RMSE & All-S $\rho$\\\midrule
Wine & 0.1373 & 0.1326 & 28--52 & 248.324 $\pm$ 68.965 & 0.714 $\pm$ 0.112\\
Cancer & 0.05933 & 0.0902 & 118 & 16.713 $\pm$ 5.180 & 0.815 $\pm$ 0.049\\
Diabetes & 0.1016 & 0.1246 & 126 & 10.207 $\pm$ 5.435 & 0.761 $\pm$ 0.212\\
Wireless & 3.696 & 3.588 & 68--72 & 14.211 $\pm$ 8.328 & 0.020 $\pm$ 0.193\\
Digits & 56.04 & 55.83 & 296--304 & 873.021 $\pm$ 96.476 & 0.552 $\pm$ 0.016\\
CIFAR-10 & 37.16 & 36.84 & 288--296 & 2427.306 $\pm$ 728.128 & 0.277 $\pm$ 0.007\\
Fashion-MNIST & 37.69 & 37.24 & 296--300 & 2077.943 $\pm$ 571.038 & 0.263 $\pm$ 0.010\\
\bottomrule\end{tabular}
\end{table}

Panel (a) uses the binary comparator times from Table~\ref{tab:accuracy-time} as targets. After warm-up, separate timing pilots set the draw count before three evaluation runs per budget. All-S timings include coalition generation, fitting and curvature solves. They exclude calibration and scoring against the reference.
Panel (b) documents the original ten-seed comparison used in the All-S accuracy row of Table~\ref{tab:accuracy-time}. Its multiclass budgets came from the earlier M1 timing runs, and its image scores used 762,147 reference permutations for CIFAR-10 and 503,517 for Fashion-MNIST. Rescoring those same ten estimates against the final references gives mean RMSEs of $2416.155$ and $2153.362$ in table units, respectively, and mean $\rho$ of $0.244$ and $0.259$. Panel (c) reports a separate three-seed evaluation at the current M1 times in Table~\ref{tab:accuracy-time} using the final references in Table~\ref{tab:game-splits}. The binary runs use draw counts calibrated in advance, so their measured times can exceed their targets. On the five multiclass tasks ($\lambda=1$), All-S samples independent blocks of four draws, one per size stratum, and shares each fitted softmax head across all candidate additions. At the deadline we score the average over all draws in completed blocks. For the multiclass tasks, panels (b,c) report the median time of the last completed block. Panels (a) and (c) share the same three binary M1-budget runs. On CIFAR-10, All-S underestimates the mean value per training data point in each of the ten original runs. The mean signed error across runs is $-0.207$ in unscaled utility units, compared with a mean RMSE of $0.242$.
\subsection{Time-Calibrated Permutation Budgets}\label{app:permutation-budgets}
On each binary task we calibrated a serial permutation budget by dividing each deterministic method's Table~\ref{tab:accuracy-time} runtime by the measured time per permutation and rounding to the nearest positive integer. The per-permutation time is the mean over five timed serial runs of ten permutations after warm-up (28.43 ms on Cancer and 49.92 ms on Diabetes). The resulting budgets are estimates of equal cost on the benchmark machine. Each MC score in Table~\ref{tab:matched} averages five independent estimates. A separate one-million-permutation reference was shared by all methods on the same split. Neither the five repeats nor the reference's permutation batches represent repeated draws of a training dataset.

\begin{table}[h]
\centering\caption{Binary comparisons at calibrated serial budgets. Both error columns report RMSE ($\times10^4$).}
\label{tab:matched}
\begin{tabular}{llrrr}\toprule
Dataset & Method & Permutations & Method RMSE & MC RMSE\\\midrule
Breast Cancer & \textsc{SCALE-M1} & 2 & 1.130 & 98.248\\
 & \textsc{SCALE-U1} & 3 & 1.651 & 68.431\\
 & \textsc{SCALE-U2} & 5 & 1.561 & 44.286\\
Diabetes & \textsc{SCALE-M1} & 2 & 0.697 & 65.121\\
 & \textsc{SCALE-U1} & 2 & 1.648 & 65.121\\
 & \textsc{SCALE-U2} & 5 & 1.567 & 42.105\\\bottomrule
\end{tabular}
\end{table}
\subsection{Which Part of the Approximation Improves?}\label{app:utility-contrast}
For Iris and Digits (classes 0, 1, and 2), we retain four training points per class and evaluate utility on 45 held-out points. We fit the standardization on the original 105-point training split, apply a fixed 12-dimensional random Fourier feature map (RBF kernel, seed 42), and append an intercept. For each of the $2^{12}=4096$ coalitions we evaluate the regularized softmax head ($\lambda=1$) using the reduction in mean validation cross-entropy relative to the empty model. We compare the first-order Taylor game with the full, undamped second-order Taylor game from Section~\ref{sec:utility}. For each game we compute Shapley values by enumeration.

Writing $e(S)=\tilde v(S)-v(S)$, we measure utility error over all coalitions as $\mathrm{RMSE}_v=(2^{-n}\sum_{S\subseteq N}e(S)^2)^{1/2}$. Each coalition receives equal weight, so size $k$ contributes in proportion to $\binom{n}{k}$. At $k=6$ we also report utility RMSE within that size and contrast RMSE, $(n^{-1}\sum_i C_{i,6}(e)^2)^{1/2}$. Shapley RMSE averages squared allocation errors over the 12 training points before taking the square root.

\begin{table}[ht]\centering\small
\caption{Exhaustive errors in unscaled utility units. The two utility columns average over 4,096 and 924 coalitions, respectively.}\label{tab:utility-contrast}
\begin{tabular}{llrrrr}\toprule
 & & \multicolumn{2}{c}{Utility RMSE} & Contrast RMSE & Shapley RMSE\\
Dataset & Method & All coalitions & $k=6$ & $k=6$ & All points\\\midrule
Iris & \textsc{SCALE-U1} & 0.10324 & 0.09990 & 0.00791 & 0.00358\\
     & \textsc{SCALE-U2} & 0.03204 & 0.03654 & 0.00791 & 0.00661\\
Digits & \textsc{SCALE-U1} & 0.09369 & 0.09163 & 0.00277 & 0.00116\\
       & \textsc{SCALE-U2} & 0.02148 & 0.02507 & 0.00277 & 0.00266\\\bottomrule
\end{tabular}
\end{table}

\begin{figure}[ht]\centering
\includegraphics[width=0.78\linewidth]{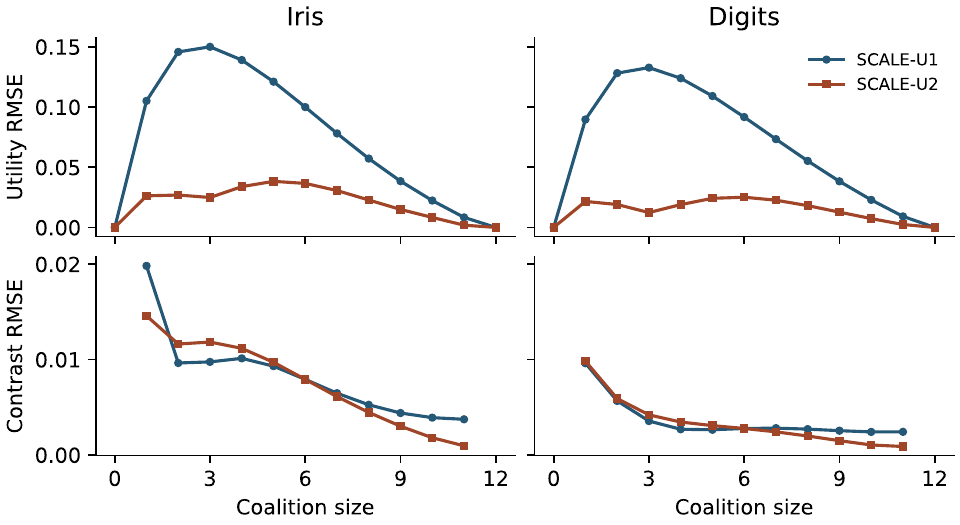}
\caption{Utility RMSE (top) and inclusion-contrast RMSE (bottom) by coalition size in the two exhaustive games. Inclusion contrasts are defined only at interior sizes.}\label{fig:utility-contrast}
\end{figure}

On these two splits, the quadratic term lowers overall utility RMSE by 69\% on Iris and 77\% on Digits, yet increases Shapley RMSE on both (Table~\ref{tab:utility-contrast}). At $k=n/2$, complementing a coalition negates its displacement from the reference point and preserves the quadratic term. Complementation pairs each coalition containing $i$ with one excluding $i$, so this term cancels exactly in every inclusion contrast. Figure~\ref{fig:utility-contrast} shows how utility and contrast errors vary across the remaining sizes. As Proposition~\ref{prop:shapley_error} predicts, allocation error depends on the signed sum of contrast errors across sizes.

\subsection{Exact Exhaustive Verification on Frozen Features}\label{app:frozen}
We sample 12 training data points and 48 validation data points from Digits classes 0 and 1 by stratified splitting with seed 42. We divide pixel intensities by 16, replicate each image across three channels, resize to $224\times224$ by bilinear interpolation, and apply ImageNet channel normalization. A frozen torchvision ResNet-18 with \texttt{IMAGENET1K\_V1} weights gives a pooled 512-dimensional feature. We normalize each feature vector to unit length and append a regularized intercept. Only the logistic head is refitted. The exact reference uses all 4,096 subsets at each penalty. For these reference fits we use an orthonormal basis for the training row span, which contains every penalized optimum. All four estimators use the full 513 coordinates. Both second-order estimators use the default damping $\alpha_k=\min\{k/(n-1),0.5\}$.
\begin{table}[h]\centering
\caption{RMSE ($\times10^4$) across training data points and median runtime in seconds on frozen Digits features. Timings use three runs after warm-up, one BLAS thread, and exclude feature extraction and exact reference generation.}\label{tab:frozen-exact}
\begin{tabular}{lrrrrrr}\toprule
 & \multicolumn{2}{c}{$\lambda=0.1$} & \multicolumn{2}{c}{$\lambda=1$} & \multicolumn{2}{c}{$\lambda=10$}\\
Method & RMSE & Seconds & RMSE & Seconds & RMSE & Seconds\\\midrule
\textsc{SCALE-U1} & 9.990 & 0.413 & 0.874 & 0.348 & 0.00954 & 0.278\\
\textsc{SCALE-U2} & 9.904 & 0.693 & 0.878 & 0.623 & 0.00981 & 0.555\\
\textsc{SCALE-M1} & 12.519 & 0.411 & 0.724 & 0.353 & 0.00702 & 0.287\\
\textsc{SCALE-M2} & 21.542 & 0.687 & 2.985 & 0.632 & 0.40781 & 0.558\\\bottomrule
\end{tabular}
\end{table}

Increasing $\lambda$ from $0.1$ to $10$ reduces the absolute RMSE of both marginal estimators in Table~\ref{tab:frozen-exact}. At $\lambda=10$, however, \textsc{SCALE-M1} is already within $7.02\times10^{-7}$ RMSE of the exact allocation in unscaled utility units. The damped curvature term shifts the values upward by $4.08\times10^{-5}$ on average. This common shift accounts for more than $99.9\%$ of the correction's squared norm, so it overwhelms the small first-order residual. Stronger regularization in parameter space does not guarantee a smaller Shapley error after a local expansion in the training weights. As an independent check, we perturbed the training weights, refitted the logistic head, and obtained the correction by central finite differences of validation utility. At $\lambda=10$ it agrees with the analytic correction to within $1.4\times10^{-11}$ for every training data point.
\clearpage
\section{Uniform Midpoint Sweeps and Downstream Time Budgets}\label{app:nodes}
\paragraph{Reference-node resolution.}
For each task, we evaluate $\hat{\boldsymbol{\phi}}^{\mathrm{M1},m}$ at $m\in\{16,32,96,384,n\}$ with the same fixed features and MC reference as in Section~\ref{sec:exsetup}. Table~\ref{tab:all-nodes} sorts the node counts within each task. Wine is the only task on which the sweep extends beyond $m=n$. For Figure~\ref{fig:nodes}\subref{fig:nodes-path}, we compute the path reference by composite Gauss--Legendre integration, using shorter intervals near zero. Doubling the quadrature order from 12 to 24 (Cancer and CIFAR-10) or from 24 to 48 (Fashion-MNIST) changes each reference vector by less than $1.3\times10^{-9}$ in relative $\ell_2$ norm. The path-to-MC RMSE is $1.228\times10^{-4}$ on Cancer, $6.461\times10^{-4}$ on Fashion-MNIST, and $6.854\times10^{-4}$ on CIFAR-10. These values include the sampling error of the discrete reference.
\begin{table}[!ht]\centering\small
\caption{Uniform midpoint estimates against discrete permutation retraining. MSE averages squared error over training data points. The absolute and relative $\ell_2$ columns use unscaled values.}\label{tab:all-nodes}
\begin{tabular}{@{}lrrrrrrr@{}}
\toprule
Dataset & $m$ & MSE ($\times10^8$) & RMSE ($\times10^4$) & $\ell_2$ & Relative $\ell_2$ & Pearson & Spearman\\
\midrule
Wine & 16 & 3804.317 & 61.679 & 0.06868 & 0.5783 & 0.8969 & 0.8450\\
 & 32 & 2390.304 & 48.891 & 0.05444 & 0.4584 & 0.9193 & 0.8781\\
 & 96 & 745.909 & 27.311 & 0.03041 & 0.2561 & 0.9537 & 0.9296\\
 & 124 ($n$) & 557.251 & 23.606 & 0.02629 & 0.2213 & 0.9587 & 0.9330\\
 & 384 & 318.261 & 17.840 & 0.01987 & 0.1673 & 0.9650 & 0.9235\\
\addlinespace[2pt]
Cancer & 16 & 28.849 & 5.371 & 0.01072 & 0.2319 & 0.9795 & 0.9391\\
 & 32 & 15.496 & 3.937 & 0.00785 & 0.1700 & 0.9871 & 0.9529\\
 & 96 & 3.195 & 1.787 & 0.00357 & 0.0772 & 0.9971 & 0.9895\\
 & 384 & 1.266 & 1.125 & 0.00224 & 0.0486 & 0.9987 & 0.9966\\
 & 398 ($n$) & 1.276 & 1.130 & 0.00225 & 0.0488 & 0.9987 & 0.9965\\
\addlinespace[2pt]
Diabetes & 16 & 22.959 & 4.792 & 0.01110 & 0.4833 & 0.8799 & 0.8153\\
 & 32 & 15.922 & 3.990 & 0.00925 & 0.4025 & 0.9174 & 0.8617\\
 & 96 & 4.840 & 2.200 & 0.00510 & 0.2219 & 0.9767 & 0.9588\\
 & 384 & 0.579 & 0.761 & 0.00176 & 0.0768 & 0.9970 & 0.9950\\
 & 537 ($n$) & 0.486 & 0.697 & 0.00161 & 0.0703 & 0.9975 & 0.9959\\
\addlinespace[2pt]
Wireless & 16 & 72.876 & 8.537 & 0.03194 & 0.8158 & 0.3715 & 0.0565\\
 & 32 & 63.461 & 7.966 & 0.02981 & 0.7613 & 0.3529 & 0.0488\\
 & 96 & 46.516 & 6.820 & 0.02552 & 0.6518 & 0.3694 & 0.0625\\
 & 384 & 20.397 & 4.516 & 0.01690 & 0.4316 & 0.5781 & 0.2471\\
 & 1400 ($n$) & 7.645 & 2.765 & 0.01035 & 0.2642 & 0.7889 & 0.5392\\
\addlinespace[2pt]
Digits & 16 & 296.748 & 17.226 & 0.06107 & 0.8434 & 0.6575 & 0.3090\\
 & 32 & 258.656 & 16.083 & 0.05702 & 0.7874 & 0.6766 & 0.3271\\
 & 96 & 173.812 & 13.184 & 0.04674 & 0.6455 & 0.7241 & 0.4012\\
 & 384 & 55.590 & 7.456 & 0.02643 & 0.3651 & 0.8406 & 0.6264\\
 & 1257 ($n$) & 21.552 & 4.642 & 0.01646 & 0.2273 & 0.8975 & 0.7707\\
\addlinespace[2pt]
CIFAR-10 & 16 & 171.350 & 13.090 & 0.05854 & 0.5924 & 0.8684 & 0.8140\\
 & 32 & 157.167 & 12.537 & 0.05607 & 0.5673 & 0.8831 & 0.8266\\
 & 96 & 133.617 & 11.559 & 0.05169 & 0.5231 & 0.9020 & 0.8422\\
 & 384 & 97.723 & 9.885 & 0.04421 & 0.4474 & 0.9206 & 0.8670\\
 & 2000 ($n$) & 56.069 & 7.488 & 0.03349 & 0.3389 & 0.9405 & 0.9127\\
\addlinespace[2pt]
Fashion-MNIST & 16 & 160.082 & 12.652 & 0.05658 & 0.6540 & 0.8462 & 0.7514\\
 & 32 & 149.433 & 12.224 & 0.05467 & 0.6319 & 0.8594 & 0.7658\\
 & 96 & 130.711 & 11.433 & 0.05113 & 0.5910 & 0.8772 & 0.7843\\
 & 384 & 99.235 & 9.962 & 0.04455 & 0.5149 & 0.8968 & 0.8026\\
 & 2000 ($n$) & 54.872 & 7.408 & 0.03313 & 0.3829 & 0.9202 & 0.8516\\
\bottomrule
\end{tabular}
\end{table}

\clearpage
\begin{figure}[!ht]
\centering
\includegraphics[width=\linewidth]{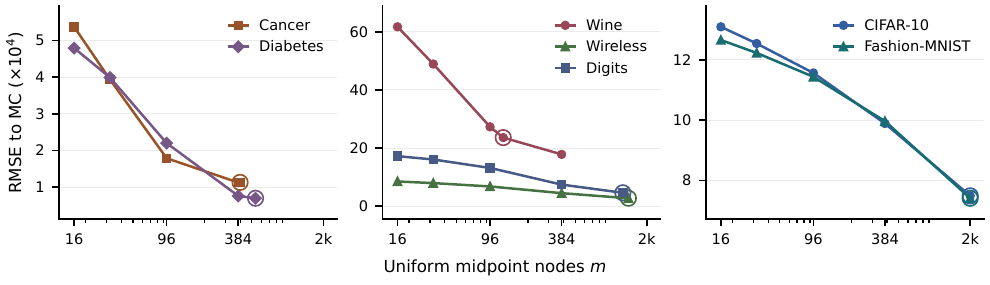}
\caption{\textsc{SCALE-M1} RMSE against the discrete permutation MC reference on all seven benchmarks. Each marker gives the RMSE across training data points at one tested node count, in the units of Table~\ref{tab:all-nodes}. Rings mark $m=n$. The panels share a logarithmic node axis and use separate vertical scales.}\label{fig:all-nodes-mc}
\end{figure}

\paragraph{Matched-budget label detection and removal.}
Table~\ref{tab:mlp-node-budget} uses the largest tested uniform node count that fits each cap. The reduced-node times are medians of three single-core runs. For each sampling seed we use the last complete valuation within the cap. For the matched CC and TMC comparison in Figure~\ref{fig:budget}\subref{fig:budget-detection}, each method runs on one core with seeds 42--51 and the same three wall-clock deadlines. These deadlines were set using the first three completion times from an earlier TMC pilot (seed 42). In each new run, CC accumulates complementary pairs through the last completed checkpoint (recorded every 20 utility evaluations) and TMC averages the marginal contributions of all completed permutations. Runs that have not produced a ranking at a deadline are counted as incomplete. At 156.78 seconds, restricting both methods to the 4 seeds with rankings from both gives CC AUROC 0.6751 (SD 0.0141) and TMC AUROC 0.8091 (SD 0.0056). All-S completed only four predecessor draws per seed at 2.44 seconds, finding a mean of 299.8 flipped labels among the lowest 400. At 402 seconds its mean AUROC reaches $0.9567$. Largest-S fits the noisy MLP on all training data points once and evaluates the validation utility decrease after each approximate deletion, using the same damped GGN matrix as All-S. The median of three single-core valuations is $0.91\,\mathrm{s}$. Its fixed ranking is available at all plotted budgets. CCN (seed 42) completed 5,313 of the 144,210 utility evaluations required for its variance pilot within the 401.96-second cap of the original sweep. OFA and S-Diff also produced no complete estimate at this cap.
\begin{table}[!ht]\centering\small
\caption{Detection AUROC on noisy CIFAR-10. In the original budget sweep (top), All-S and CC report ten-seed means and sample SDs, and TMC uses seed 42. The matched reruns (bottom) use seeds 42--51 for both methods. Metrics summarize completed runs. A dash denotes an unavailable metric.}\label{tab:mlp-node-budget}
\begin{tabular}{@{}rrccccc@{}}\toprule
Cap (s) & $m$ & \textsc{SCALE-M1} & All-S Influence & Largest-S Influence & CC & TMC\\\midrule
2.44 & 16 & .9550 & $.9297\pm.0049$ & .8999 & $.5059\pm.0161$ & --\\
5.12 & 32 & .9549 & $.9407\pm.0042$ & .8999 & $.5047\pm.0119$ & --\\
15 & 96 & .9549 & $.9512\pm.0020$ & .8999 & $.5240\pm.0203$ & --\\
60 & 384 & .9549 & $.9558\pm.0011$ & .8999 & $.5776\pm.0120$ & --\\
401.96 & 2,000 & .9549 & $.9567\pm.0004$ & .8999 & $.8111\pm.0108$ & .8007\\\bottomrule
\end{tabular}
\par\smallskip
\begin{tabular}{@{}rrrrr@{}}\toprule
Cap (s) & CC AUROC & CC runs & TMC AUROC & TMC runs\\\midrule
156.78 & $.6794\pm.0099$ & 10/10 & $.8091\pm.0056$ & 4/10\\
318.69 & $.7746\pm.0080$ & 10/10 & $.7939\pm.0182$ & 10/10\\
475.84 & $.8269\pm.0099$ & 10/10 & $.8048\pm.0170$ & 10/10\\
\bottomrule\end{tabular}
\end{table}
\begin{figure}[!ht]\centering
\includegraphics[width=.86\textwidth]{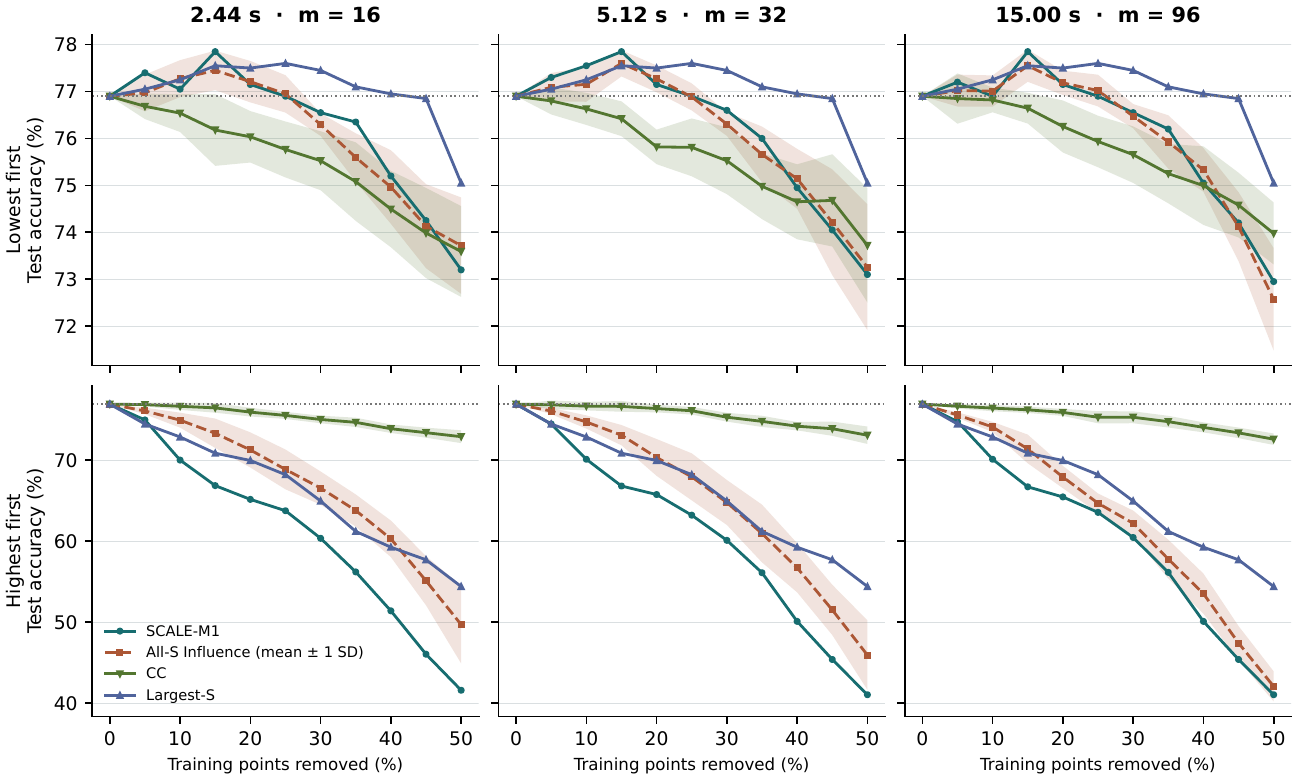}
\caption{Clean test accuracy after removing low- or high-valued training data points under three valuation budgets. The bands show one sample SD over ten seeds for All-S and CC on the fixed split.}\label{fig:deletion-grid}
\end{figure}
\begin{figure}[!ht]\centering
\includegraphics[width=.83\textwidth]{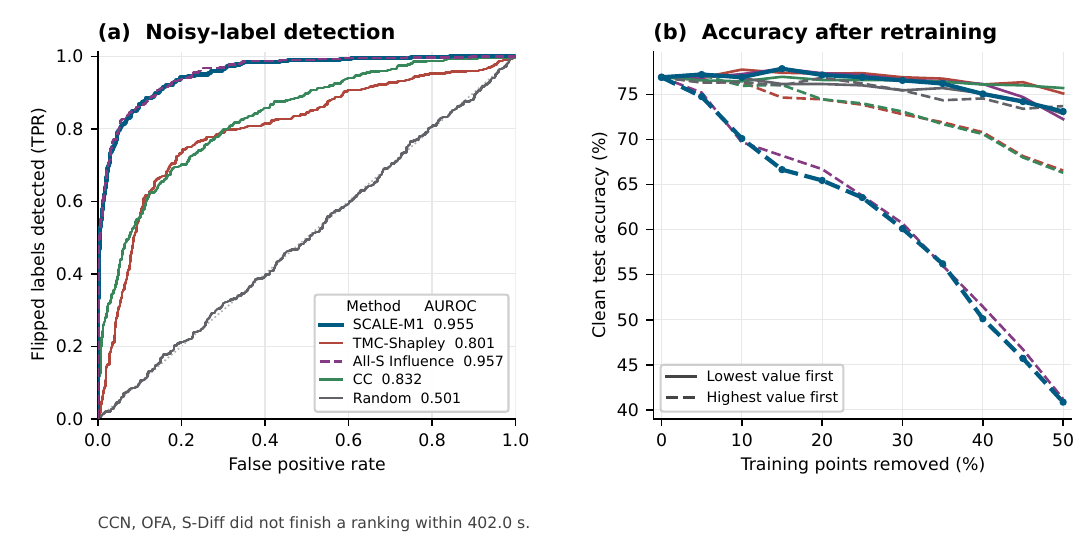}
\caption{Detection ROC and removal curves at the 401.96-second cap for the single-seed comparison. Colors follow panel (a). Lower data values are treated as stronger evidence of a flipped label.}\label{fig:full-downstream}
\end{figure}

\clearpage
\section{Notation}\label{app:notation}
\begin{table}[!ht]
\centering
\caption{The retraining game, the two \textsc{SCALE} expansion points, and derivatives at the reference fits.}\label{tab:notation}
\begin{tabular}{@{}p{0.26\textwidth}p{0.70\textwidth}@{}}\toprule
Symbol & Definition\\\midrule
\multicolumn{2}{@{}l}{\textbf{Training and valuation}}\\
$N,n,d$ & Training index set $N=\{1,\ldots,n\}$, number of training data points $n$, and parameter dimension $d$.\\
$S,k,S_k^{-i}$ & Coalition $S$ of size $k$. For an insertion of $i$, $S_k^{-i}$ is uniform over the $k$-subsets of $N\setminus\{i\}$, with $0\le k<n$.\\
$\mathbf{s},\one_S,\one,\mathbf{e}_i$ & Training weights $\mathbf{s}\in[0,1]^n$, membership vector of $S$, all-ones vector, and $i$th coordinate vector.\\
$\ell_i,L,\lambda$ & Training loss of training data point $i$, objective $L(\boldsymbol{\theta},\mathbf{s})=\sum_j s_j\ell_j(\boldsymbol{\theta})+\lambda\|\boldsymbol{\theta}\|^2/2$, and regularization coefficient $\lambda>0$.\\
$\boldsymbol{\theta},\boldsymbol{\theta}(\mathbf{s}),\boldsymbol{\theta}_S$ & Model parameters with coordinates $\theta_j$. The weighted fit $\boldsymbol{\theta}(\mathbf{s})$ minimizes $L(\boldsymbol{\theta},\mathbf{s})$, and the coalition fit is $\boldsymbol{\theta}_S=\boldsymbol{\theta}(\one_S)$.\\
$U(\boldsymbol{\theta}),F(\mathbf{s}),v(S)$ & Model utility $U(\boldsymbol{\theta})=L_{\mathrm{val}}(\mathbf{0})-L_{\mathrm{val}}(\boldsymbol{\theta})$ for mean validation loss $L_{\mathrm{val}}$. Weighted utility $F(\mathbf{s})=U(\boldsymbol{\theta}(\mathbf{s}))$ agrees at each vertex with the true game $v(S)=F(\one_S)$.\\
$\phi_i(f),\Delta v$ & Shapley value of $i$ for a set function $f$. The target is $\phi_i(v)$ and the total gain is $\Delta v=v(N)-v(\varnothing)$.\\
\midrule
\multicolumn{2}{@{}l}{\textbf{Expansion points and displacements}}\\
$\bar{\mathbf{s}}_k^{\mathrm{U}},\boldsymbol{\theta}_k$ & Utility expansion point $\bar{\mathbf{s}}_k^{\mathrm{U}}=(k/n)\one$ for coalitions of size $k$, with reference fit $\boldsymbol{\theta}_k=\boldsymbol{\theta}(\bar{\mathbf{s}}_k^{\mathrm{U}})$.\\
$t_k,\bar{\mathbf{s}}_k^{\mathrm{M}}$ & Marginal expansion point $\bar{\mathbf{s}}_k^{\mathrm{M}}=t_k\one$, where $t_k=(k+1/2)/n$. Both endpoints of an insertion from size $k$ to $k+1$ use this point.\\
$\mathbf{z},\mathbf{u}_S$ & Coalition membership vector $\mathbf{z}=\one_S$ (Section~\ref{sec:utility}) and displacement $\mathbf{u}_S=\one_S-\bar{\mathbf{s}}_k^{\mathrm{U}}$ for $|S|=k$ (Appendix~\ref{app:proof-allocation}).\\
$\tau,\mathbf{X}_{i,k}$ & Uniform insertion weight $\tau\in[0,1]$, independent of $S_k^{-i}$, and random weight vector $\mathbf{X}_{i,k}=\one_{S_k^{-i}}+\tau \mathbf{e}_i$ on the insertion path.\\
\midrule
\multicolumn{2}{@{}l}{\textbf{Parameter and weight derivatives}}\\
$\mathbf{g}_i(\boldsymbol{\theta}),H(\mathbf{s})$ & Parameter gradient $\mathbf{g}_i(\boldsymbol{\theta})=\nabla_{\boldsymbol{\theta}}\ell_i(\boldsymbol{\theta})$ and $d\times d$ training Hessian $H(\mathbf{s})=\nabla_{\boldsymbol{\theta}}^2 L(\boldsymbol{\theta}(\mathbf{s}),\mathbf{s})$.\\
$\mathbf{h}(\mathbf{s})$ & Adjoint vector solving $H(\mathbf{s})\mathbf{h}(\mathbf{s})=\nabla_{\boldsymbol{\theta}} U(\boldsymbol{\theta}(\mathbf{s}))$.\\
$\mathbf{a}_k^A,a_{i,k}^A$ & Weight gradient $\mathbf{a}_k^A=\nabla_{\mathbf{s}}F(\bar{\mathbf{s}}_k^A)$ and component $a_{i,k}^A=(\mathbf{a}_k^A)_i$ for $A\in\{\mathrm{U},\mathrm{M}\}$.\\
$a_i(t)$ & Derivative $\partial_i F(t\one)$ along the diagonal path, with $a_{i,k}^{\mathrm{U}}=a_i(k/n)$ and $a_{i,k}^{\mathrm{M}}=a_i(t_k)$.\\
$\bar a_k^{\mathrm{U}}$ & Mean weight derivative at the size-$k$ utility center, $\bar a_k^{\mathrm{U}}=\frac{1}{n}\sum_{j=1}^n a_{j,k}^{\mathrm{U}}$.\\
$B(\mathbf{s}),B_k^A$ & Weight Hessian $B(\mathbf{s})=\nabla_{\mathbf{s}}^2 F(\mathbf{s})$ evaluated at the corresponding reference point as $B_k^A=B(\bar{\mathbf{s}}_k^A)$ for $A\in\{\mathrm{U},\mathrm{M}\}$.\\
$N_{\mathrm{ref}},T_{\mathrm{prep}},T_{\mathrm{curv}}$ & Number of reference points, per-point cost of fitting and assembling gradients and the training Hessian, and additional per-point derivative cost for curvature.\\
\bottomrule\end{tabular}
\end{table}
\clearpage
\begin{table}[!ht]
\centering
\caption{Estimators, inclusion contrasts, and quantities used in the proofs of Propositions~\ref{prop:size_allocation}--\ref{prop:path_error}.}\label{tab:notation-proofs}
\begin{tabular}{@{}p{0.26\textwidth}p{0.70\textwidth}@{}}\toprule
Symbol & Definition\\\midrule
\multicolumn{2}{@{}l}{\textbf{Estimator outputs}}\\
$q_k^{(1)}(\mathbf{s}),q_k^{(2)}(\mathbf{s})$ & Linear and quadratic Taylor polynomials of $F$ at $\bar{\mathbf{s}}_k^{\mathrm{U}}$.\\
$\tilde v^{\mathrm{U1}},\tilde v^{\mathrm{U2}}$ & Approximate games obtained by evaluating the respective polynomial $q_{|S|}^{(r)}$ at $\one_S$ for $r=1,2$.\\
$\Delta_i v(S),\mu_{i,k}$ & Insertion gain $v(S\cup\{i\})-v(S)$ for $i\notin S$, and its mean $\E[\Delta_i v(S_k^{-i})]$.\\
$\hat\mu_{i,k}^{\mathrm{M1}},\hat\mu_{i,k}^{\mathrm{M2}}$ & Estimates of $\mu_{i,k}$ given by $a_{i,k}^{\mathrm{M}}$ and $a_{i,k}^{\mathrm{M}}+\delta_{i,k}$, respectively.\\
$\delta_{i,k}$ & Mean quadratic correction to a size-$k$ insertion in \textsc{SCALE-M2}.\\
$\tilde q_k^{(r)}(\mathbf{x}),R_k^{(r)}(\mathbf{x})$ & Order-$r$ Taylor polynomial of $F$ at $\bar{\mathbf{s}}_k^{\mathrm{M}}$ and its remainder $R_k^{(r)}(\mathbf{x})=F(\mathbf{x})-\tilde q_k^{(r)}(\mathbf{x})$, for $r\in\{1,2\}$.\\
$\hat\phi_i^A$ & Shapley estimate for method $A\in\{\mathrm{U1},\mathrm{U2},\mathrm{M1},\mathrm{M2}\}$. The U methods compute $\phi_i(\tilde v^A)$ and the M methods compute $n^{-1}\sum_{k=0}^{n-1}\hat\mu_{i,k}^A$.\\
\midrule
\multicolumn{2}{@{}l}{\textbf{Within-size contrasts and quadratic allocation (Propositions~\ref{prop:size_allocation}--\ref{prop:shapley_error})}}\\
$A_k,D_k,C_{i,k}(f)$ & For fixed $i$ and a uniform size-$k$ coalition, $A_k=\E[f(S)\mid i\in S,|S|=k]$ and $D_k=\E[f(S)\mid i\notin S,|S|=k]$. The inclusion contrast is $C_{i,k}(f)=A_k-D_k$ for $0<k<n$.\\
$e^{\mathrm{U}r},p_k$ & Utility approximation error $e^{\mathrm{U}r}(S)=\tilde v^{\mathrm{U}r}(S)-v(S)$ for $r\in\{1,2\}$, and inclusion probability $p_k=\frac{k}{n}$. The contrast $C_{i,k}(e^{\mathrm{U}r})$ gives the signed layer error in Equation~\eqref{eq:shapley_error}.\\
$P,\mathcal B$ & Projection $P=I-\one\one^\top/n$ onto the zero-sum weight directions and projected Hessian $\mathcal B=PB_k^{\mathrm{U}}P$ at fixed $k$.\\
$d_{i,k},\bar d_k,T_k$ & Diagonal entry $d_{i,k}=\mathcal B_{ii}$, mean diagonal $\bar d_k=\frac{1}{n}\sum_j d_{j,k}$, and trace $T_k=n\bar d_k$.\\
$Q_k(S),b,p_b,h_b$ & In Appendix~\ref{app:proof-allocation}, $\mathbf{z}=\one_S$, $Q_k(S)=\mathbf{z}^\top\mathcal B \mathbf{z}$, and $b=z_i$. Given $b$ and $k$, $p_b$ and $h_b$ are the probabilities of including a specified other training data point and a specified pair of other training data points, respectively.\\
$\Delta p,\Delta h$ & Conditional probability differences $p_1-p_0$ and $h_1-h_0$ at fixed $k$.\\
$\epsilon_k^{\mathrm{U}r},\rho_k,M_{j,k}$ & Size-$k$ bound $\max_{|S|=k}|e^{\mathrm{U}r}(S)|$, distance $\rho_k=\|\mathbf{u}_S\|$, and bound on the $j$th weight derivative along segments from $\bar{\mathbf{s}}_k^{\mathrm{U}}$ to size-$k$ vertices.\\
\midrule
\multicolumn{2}{@{}l}{\textbf{Continuous attribution and quadrature (Proposition~\ref{prop:path_error})}}\\
$M(\mathbf{s}),\partial_iM(t\one)$ & Expected $v(S)$ under independent inclusion probabilities $s_j$, and its $i$th partial derivative at uniform weight $t$.\\
$\hat{\phi}_i^{\mathrm{M1},\infty},\hat{\phi}_i^{\mathrm{M1},m}$ & Path integral $\int_0^1 a_i(t)\,dt$ and its composite midpoint approximation with $m$ equal intervals. At $m=n$, the approximation equals $\hat\phi_i^{\mathrm{M1}}$.\\
$h,c$ & Interval width $h=1/m$ and interval midpoint $c$ in the quadrature bound.\\
\bottomrule\end{tabular}
\end{table}
\end{document}